%% file: main.tex
\pdfoutput=1

\documentclass{article}

\usepackage{microtype}
\usepackage{graphicx}
\usepackage{subcaption}
\usepackage{booktabs} 

\usepackage{hyperref}

\usepackage[preprint]{icml2027}
\usepackage{enumerate}
\usepackage{enumitem}

\usepackage{amsmath}
\usepackage{amssymb}
\usepackage{mathtools}
\usepackage{amsthm}

\usepackage[capitalize,noabbrev]{cleveref}

\usepackage{colortbl}
\usepackage{multirow}
\usepackage{array}
\usepackage{placeins}
\usepackage{stfloats}
\usepackage{tikz}
\usepackage{pgfplots}
\pgfplotsset{compat=1.18}
\usetikzlibrary{arrows.meta,positioning,shapes.geometric,fit,calc,backgrounds}

\theoremstyle{plain}
\newtheorem{theorem}{Theorem}[section]
\newtheorem{proposition}[theorem]{Proposition}

\theoremstyle{definition}

\theoremstyle{remark}

\definecolor{antipodeblue}{HTML}{1F5AA6}
\definecolor{antipodedark}{HTML}{13386B}
\definecolor{accentteal}{HTML}{0D9488}
\definecolor{igorange}{HTML}{D97706}
\definecolor{mattrgray}{HTML}{5B6472}
\definecolor{rowhl}{HTML}{FAF0F4}
\definecolor{panelbg}{HTML}{F7F9FC}
\definecolor{warnred}{HTML}{B91C1C}

\newcommand{\R}{\mathbb{R}}
\newcommand{\E}{\mathbb{E}}
\newcommand{\1}{\mathbf{1}}
\newcommand{\0}{\mathbf{0}}
\newcommand{\calM}{\mathcal{M}}
\newcommand{\calT}{\mathcal{T}}
\newcommand{\calG}{\mathcal{G}}
\newcommand{\calH}{\mathcal{H}}
\newcommand{\TopK}{\operatorname{TopK}}
\newcommand{\RMS}{\operatorname{RMS}}
\newcommand{\Cov}{\operatorname{Cov}}
\newcommand{\diag}{\operatorname{diag}}
\newcommand{\clip}{\operatorname{clip}}
\newcommand{\best}[1]{\textbf{#1}}

\icmltitlerunning{Antipode: Scalable Binary Attribution via Dual-Shell Optimization and Trajectory Readout}

\begin{document}

\twocolumn[
  \icmltitle{Scalable Binary Attribution via Dual-Shell Optimization and Trajectory Readout}

  \icmlsetsymbol{equal}{*}


  \begin{icmlauthorlist}
    \icmlauthor{Zihan Gu}{aff1,aff2}
    \icmlauthor{Jiangcan Jia}{aff3}
    \icmlauthor{Junchi Zhang}{aff4}
    \icmlauthor{Lulu Zhao}{aff5}
    \icmlauthor{Wenbo Su}{aff5}
    \icmlauthor{Hua Zhang}{aff1,aff2}
  \end{icmlauthorlist}

  \icmlaffiliation{aff1}{Institute of Information Engineering, Chinese Academy of Sciences}
  \icmlaffiliation{aff2}{School of Cyber Security, University of Chinese Academy of Sciences}
  \icmlaffiliation{aff3}{East China Normal University}
  \icmlaffiliation{aff4}{Fudan University}
  \icmlaffiliation{aff5}{Alibaba Group}

  \icmlcorrespondingauthor{Zihan Gu}{guzihan@iie.ac.cn}

  \icmlkeywords{Machine Learning, ICML, Attribution, Mechanistic Interpretability, Binary Optimization}

  \vskip 0.3in
]

\printAffiliationsAndNotice{}  

\input{sections/01_intro}

\input{sections/02_related}
\input{sections/03_method}
\input{sections/04_experiments}
\input{sections/05_conclusion}

\bibliography{references}
\bibliographystyle{icml2027}

\clearpage
\input{sections/appendix}

\end{document}

%% file: sections/01_intro.tex
\begin{abstract}
Circuit discovery and targeted model editing both rely on attribution to identify which components to retain, replace, or remove. These interventions are binary, yet many attribution methods optimize continuous masks whose performance can degrade after thresholding. Searching directly over binary masks avoids this mismatch, but a single scalar reward provides little guidance on how to assign credit across millions of components.
We introduce \textbf{Antipode}, a scalable attribution framework that evaluates strictly binary interventions while using dense, per-component gradients to learn a ranking. At each step, our dual-shell approach perturbs the ranking scores in opposite directions to construct a sparse mask and a dense mask. The dense mask can reveal interactions that the sparse mask misses when cooperating components are inactive. Antipode uses gradients evaluated at both masks to update the shared ranking scores. A streaming trajectory readout tracks scores and gradients in linear space and uses validation data to select a single ranking for all test sparsities.
From circuits of $156$ components to attribution problems involving $2.75$ million units, Antipode ranks first on ten of twelve benchmarks, achieving $98.5\%$ of the best score on average. These results show that large-scale attribution can exploit dense gradient information while remaining strictly binary throughout evaluation.
\end{abstract}
\vspace{-15pt}

\section{Introduction}
\label{sec:intro}

Attribution becomes actionable when it identifies which internal components to keep, replace, or remove. In mechanistic interpretability, circuit discovery isolates attention heads, edges, or neurons whose retained activations sustain a behavior \citep{conmy2023acdc,hanna2024faith,mueller2025mib}. In behavioral surgery, parameter attribution pinpoints the sparse weight updates $\Delta\theta$ behind habits or safeguards learned during SFT or RL \citep{arora2026mattr}. Across $N = 156$ to $2.75 \times 10^6$ units, both tracks share a single binary evaluation contract: each unit takes a mask $m_i \in \{0,1\}$, and one ranking must yield effective top-$k$ binary subsets across sparsities $k$.

Continuous mask-learning methods make this search differentiable by relaxing binary indicators to fractional gates \citep{decao2020diffmask,csordas2021modular,davies2023dbm,bhaskar2024edgepruning}. For example, \textsc{MAttr} \citep{arora2026mattr} learns a shared ranking across sampled budgets $k$ via a calibrated sigmoid top-$k$ approximation. However, fractional gates blend clean and counterfactual activations in ways no binary choice reproduces; even for a smooth objective, thresholding the optimal soft mask can select the inferior binary subset. At billion-parameter scale, differentiating through duplicated masked weights also risks exhausting GPU memory.

An alternative is to search directly over binary masks without relaxation. In vision, \textsc{TRACE} \citep{gu2026trace} samples fixed-size subsets and updates its distribution from top-scoring draws; in our diagnostics, we also evaluate our anchor-swap adaptation (\textsc{AS-TRACE}) for multi-sparsity search. Yet as dimensionality reaches millions, target subsets shrink exponentially in uniform mass, and scalar rewards alone incur $\Omega(N/B)$ natural-gradient variance that can exceed the squared bias removed. \emph{How can we obtain dense per-component feedback while evaluating strictly binary interventions?}

\textbf{Antipode} resolves this tension by decoupling discrete forward evaluation from continuous score-space optimization.
At each step, it forms a pair of antithetic binary masks by perturbing ranking scores in opposite directions and selecting top-$k$ units across complementary sparse and dense shells.
This dual-shell design exposes cooperative interactions: if two components interact through a product of their gates, the derivative with respect to one vanishes whenever the other is off, whereas the denser partner probe activates the missing unit and reveals its contribution.
Antipode maps these white-box vertex sensitivities into zero-mean tangent-space updates via an Implicit Fermi--Dirac (\textsc{IFD}) Jacobian (using normalized \textsc{IFD}, or \textsc{NIFD}, for high-variance RL and uncentered \textsc{Sparse} updates for zero-background dictionaries), stabilized by hierarchical adaptive damping.
For LLM parameter attribution, Antipode patches selected weight slices in place and restores them bit for bit after each evaluation, avoiding duplicated weight graphs.
Figure~\ref{fig:overview} compares how soft masking, forward-only search, and Antipode identify edges in GPT-2 Small that favor ``Mary'' over ``John'' \citep{wang2023ioi,mueller2025mib}.

\input{sections/fig_teaser}

Because the sampled budget $k$ varies across orders of magnitude during search, the final score iterate can over-reflect recent shells.
Our Streaming Trajectory Readout (\textsc{STR}) maintains $O(N)$ streaming summaries of scores and gradients at zero additional training-oracle cost, scores them once on a disjoint validation set, and freezes a single ranking for all test sparsities.

We evaluate Antipode across twelve benchmarks spanning circuit discovery, neuron attribution, synthetic interference \citep{olah2025interference}, and SFT and RL parameter attribution on GPT-2 Small, Llama-3.1-8B \citep{grattafiori2024llama3}, Llama-3.2-1B \citep{meta2024llama32}, and Qwen3.5-9B \citep{qwen2026qwen35}, alongside a low-dimensional ViT-B/16 phase-boundary diagnostic.
Across ten evaluated methods, Antipode achieves the top primary score on ten of the twelve benchmarks ($98.5\%$ mean relative-to-best).
On Llama-3.1-8B subject--verb agreement \citep{marks2025sfc}, Antipode reaches $50\%$ accuracy with $91$ neurons versus $631$ for \textsc{MAttr}.
The two benchmarks where Antipode does not rank first illustrate complementary regime boundaries: on \textbf{IdRL-Llama1B}, higher-reward gradient baselines collapse mathematical reasoning (\textsc{GSM8K}) whereas Antipode preserves it; on \textbf{RefRL-Qwen9B}, ultra-short RL leaves low parameter-delta signal-to-noise ratio at canonical budget, where Antipode still leads \textsc{MAttr} and reasoning controls while reaching dense orthogonalization performance under $10\times$ rollouts.

Our work makes three primary contributions:
\begin{itemize}[leftmargin=1.5em,nosep]
\item \textbf{Binary Attribution Paradigm:} We scale strictly binary mask attribution to million-unit LLM circuits and parameters without continuous forward gates.
\item \textbf{Antipode Framework:} We combine antithetic dual-shell probes, \textsc{IFD}/\textsc{NIFD} tangent updates with hierarchical damping, $O(N)$ \textsc{STR}, and zero-bit-drift patching.
\item \textbf{Empirical \& Scaling Validation:} Across twelve benchmarks and tenfold scaling sweeps, Antipode Pareto-dominates \textsc{MAttr}, preserves RL reasoning, and validates each component via ablations.
\end{itemize}

%% file: sections/fig_teaser.tex
\begin{figure*}[t]
\vspace{-3pt}
\centering
\includegraphics[width=.85\textwidth]{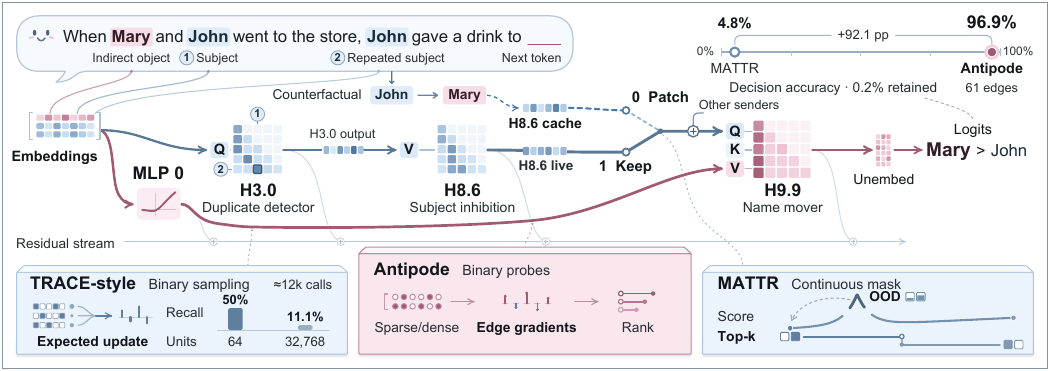}
\par\vspace{-5pt}
\caption{\textbf{Paradigm comparison on \textsc{MIB-IOI}.} On the Mechanistic Interpretability Benchmark (\textsc{MIB}) GPT-2 Small indirect object identification (\textsc{IOI}) circuit \citep{mueller2025mib}, soft gates blend live and counterfactual activations and can round to a worse binary circuit; forward-only \textsc{AS-TRACE} (our anchor-swap \textsc{TRACE} variant) loses recall as $N$ grows; Antipode probes strictly binary circuits while differentiating in score space.}
\label{fig:overview}
\vspace{-16pt}
\end{figure*}

%% file: sections/02_related.tex
\section{Related Work}
\label{sec:related}

\textbf{First-Order and Relevance Attribution.}
Backpropagation estimators include \textsc{I$\times$G} \citep{shrikumar2017ixg}, \textsc{IG}/\textsc{MC-IG} \citep{sundararajan2017ig,arora2026mattr}, Conductance \citep{dhamdhere2019conductance}, \textsc{EG} \citep{erion2021eg}, and \textsc{KernelSHAP} \citep{lundberg2017shap}. For circuits, \textsc{ACDC} \citep{conmy2023acdc,geiger2025causal}, \textsc{AtP}/\textsc{EAP}/\textsc{AtP*} \citep{syed2024atp,kramar2024atpstar}, \textsc{EAP-IG}/\textsc{NAP-IG} \citep{hanna2024faith}, and sparse feature circuits \citep{marks2025sfc} approximate activation patching, while \textsc{AttnLRP} \citep{achtibat2024attnlrp}, \textsc{RelP} \citep{jafari2025relp}, and \textsc{GIM} \citep{edin2026gim} stabilize relevance propagation. Because single-shot scores do not optimize discrete subsets, they saturate on million-unit circuits and degrade RL reasoning; Antipode instead probes binary subsets iteratively.

\textbf{Differentiable Mask Learning.}
Soft-mask methods optimize continuous gates with $L_0$/$L_1$ penalties, including DiffMask \citep{decao2020diffmask}, modular masks \citep{csordas2021modular}, \textsc{DBM} \citep{davies2023dbm}, and \textsc{Node}/\textsc{Edge Pruning} \citep{louizos2018l0,bhaskar2024edgepruning}. \textsc{MAttr} \citep{arora2026mattr} shares one ranking across budgets $k$ via differentiable top-$k$ \citep{wijk2025difftopk}, noting in Appendix~D.2 that naive hard-forward straight-through variants lose accuracy. Antipode keeps forward passes strictly binary and applies the Fermi--Dirac Jacobian solely in score space.

\textbf{Discrete Search and Behavioral Editing.}
Forward-only \textsc{TRACE} \citep{gu2026trace} pairs Cross-Entropy sampling \citep{rubinstein1999cem} with Gumbel-top-$k$ \citep{kool2019gumbel} without gradients; building on conditional Bernoulli laws \citep{chen1997conditional} and natural gradients \citep{amari1998natural,ollivier2017igo}, we formalize its $\Omega(N/B)$ variance barrier. For behavioral editing, synthetic interference \citep{olah2025interference} exposes weight superposition, while dense refusal methods such as \textsc{Abliteration} \citep{arditi2024abliteration} and \textsc{URIAL} \citep{lin2024urial} edit activations or prompts globally; Antipode isolates $\le 5\%$ of weight deltas surgically.

%% file: sections/03_method.tex
\section{Method}
\label{sec:method}

Antipode decouples strictly binary forward evaluation from continuous white-box credit assignment (Section~\ref{sec:method_theory}), then builds the score-space optimizer (Section~\ref{sec:method_opt}) and the trajectory readout and zero-copy execution layer that scale to million-unit models (Section~\ref{sec:method_str}).

\subsection{Strictly Binary Attribution Paradigm}
\label{sec:method_theory}

Let $m \in \{0,1\}^N$ be a binary mask over $N$ units and $\calM_k = \{m \in \{0,1\}^N : \sum_i m_i = k\}$ the cardinality-$k$ shell ($1 \le k < N$). For circuits and neurons, $m_i = 1$ retains unit $i$'s clean activation and $m_i = 0$ substitutes its cached counterfactual activation. For parameter attribution from starting checkpoint $\theta_0$ to target $\theta^\star$ ($\Delta\theta = \theta^\star - \theta_0$), let $\theta_i$ replace only unit $i$'s weights in $\theta_0$ with their values in $\theta^\star$, and set $\Delta\theta_i = \theta_i - \theta_0$; then
\begin{equation}
\theta(m) = \theta_0 + \sum_{i=1}^{N} m_i \Delta\theta_i, \quad m \in \{0,1\}^N.
\label{eq:param_interp}
\end{equation}
SFT recovery sets $\theta_0 = \theta_{\mathrm{base}}$ and $\theta^\star = \theta_{\mathrm{ft}}$; RL behavioral removal sets $\theta_0 = \theta_{\mathrm{inst}}$ and $\theta^\star = \theta_{\mathrm{base}}$ ($\Delta\theta = \theta_{\mathrm{base}} - \theta_{\mathrm{inst}}$).

Querying binary vertex $m$ returns a higher-is-better objective $f(m)$ and white-box sensitivity $g(m) \in \R^N$, where $g_i(m)$ measures gate $i$'s local off-to-on effect. For supervised loss $\mathcal{L}(m)$, $f(m) = -\mathcal{L}(m)$ and $g(m) = -\nabla_m \mathcal{L}(m)$. For non-differentiable RL rewards, following \citet{arora2026mattr}, we draw $G$ completions $\{y_{p,j}\}_{j=1}^G$ of lengths $L_{p,j}$ from $\pi_{\theta(m)}$ per prompt $x_p$ ($p=1,\dots,P$), compute within-prompt group-normalized advantages $A_{p,j}$ \citep{shao2024deepseekmath}, and differentiate the length-normalized surrogate
\begin{equation}
\small
\widehat{J}_{\mathrm{RL}}(m) = \frac{1}{PG}\!\sum_{p,j}\!\frac{A_{p,j}}{L_{p,j}}\!\sum_{\ell}\!\log\pi_{\theta(m)}(y_{p,j,\ell}|x_p,y_{p,j,<\ell}),
\label{eq:rl_surrogate}
\end{equation}
where $y_{p,j,<\ell}$ precedes token $\ell$. We take $g(m) = \nabla_m \widehat{J}_{\mathrm{RL}}(m)$ holding completions and advantages fixed; dividing by $L_{p,j}$ normalizes weight across response lengths.

\textbf{Mechanism I: Soft-to-Hard Mismatch, Overfitting, and Graph Duplication.}
Continuous relaxations $\tilde{m}_i \in [0,1]$ blend off and on activations or weights. Even when $\sum_i \tilde{m}_i = k$, rounding the $k$ largest gates of a continuous optimum can miss the best binary subset:
\begin{proposition}[Soft-to-hard ranking reversal]
\label{prop:soft_hard}
There exists a smooth polynomial $\tilde{f}$ on $\{(x, 1-x) : 0 \le x \le 1\}$ with $\tilde{f}(0,1) < \tilde{f}(1,0)$ whose every global continuous maximizer satisfies $x^\star < 1/2$; hard top-$1$ rounding therefore selects the inferior binary endpoint $(0,1)$.
\end{proposition}
Fractional forward gates also invite long-horizon overfitting and require duplicated differentiable LLM weight graphs. Evaluating strictly at binary vertices removes all three failure modes at the source.

\textbf{Mechanism II: Scalar Credit-Assignment Barrier.}
Forward-only discrete search, such as \textsc{TRACE} \citep{gu2026trace}, preserves binary semantics, but scalar-only feedback $f(m)$ hits two bottlenecks. First, under uniform draws on $\calM_k$ at fixed fraction $k/N \in (0,1)$, any subexponential target set shrinks exponentially in mass with $N$. Second, scalar natural-gradient credit assignment suffers dimension-amplified variance. Let $q_\eta(m) \propto \exp(\eta^\top m)\1[m\in\calM_k]$ be the conditional Bernoulli law \citep{chen1997conditional} with scores $\eta \in \R^N$, mean $\mu = \E_{q_\eta}[m]$, and Fisher covariance $F = \Cov_{q_\eta}(m)$. Fixed cardinality makes $q_\eta$ shift-invariant, so $\ker(F) = \mathrm{span}\{\1\}$ and $F \succ 0$ on the zero-sum tangent space $\calT = \{v \in \R^N : \sum_i v_i = 0\}$ with mean-centering projector $P_{\calT}$, pseudoinverse $F^+$, and squared Fisher norm $\|v\|_F^2 = v^\top F v$. The expected score $J(\eta) = \E_{q_\eta}[f(m)]$ has natural gradient $h = F^+ \nabla_\eta J = F^+ \Cov_{q_\eta}(m, f(m))$, giving the steepest first-order gain per unit Fisher step:
\begin{proposition}[Proxy--residual decomposition]
\label{prop:proxy_res}
For any fixed proxy $a \in \R^N$ (e.g., $a = \E_{q_\eta}[g(m)]$), the natural gradient $h \in \calT$ obeys
\begin{equation}
h = P_{\calT} a + F^+ \Cov_{q_\eta}\!\left(m,\, f(m) - a^\top m\right),
\label{eq:proxy_res}
\end{equation}
and uniquely minimizes $\E_{q_\eta}[(f(m) - J(\eta) - d^\top(m-\mu))^2]$ over $d \in \calT$.
\end{proposition}

Define scalar prediction error $r(m) = f(m) - J(\eta) - a^\top(m-\mu)$ and proxy bias $\delta = h - P_{\calT}a$ with $D = \|\delta\|_F^2$. Draw $B$ independent queries $m_b \sim q_\eta$ with mutually independent noisy observations $Y_b = f(m_b) + \xi_b$ ($\E[\xi_b \mid m_b]=0$, $\mathrm{Var}(\xi_b \mid m_b) = \sigma^2(m_b)$) and observed residuals $\tilde{r}_b = Y_b - J(\eta) - a^\top(m_b-\mu) = r(m_b) + \xi_b$. With $J(\eta)$, $\mu$, and $F$ known, $\widehat{h}_B = P_{\calT}a + B^{-1}\sum_{b=1}^B F^+(m_b-\mu)\tilde{r}_b$ is unbiased for $h$; $\widehat{h}_B(\gamma_{\mathrm{res}}) = P_{\calT}a + \gamma_{\mathrm{res}}(\widehat{h}_B - P_{\calT}a)$ interpolates between pure proxy ($\gamma_{\mathrm{res}}=0$) and full correction ($\gamma_{\mathrm{res}}=1$).
\begin{theorem}[Exact risk of an unshrunk residual estimator]
\label{thm:risk_identity}
Let $\ell(m) = (m-\mu)^\top F^+(m-\mu)$ be the leverage of $m$. Under the assumptions above,
\begin{equation}
\E\big\|\widehat{h}_B - h\big\|_F^2 = \frac{\E_{q_\eta}\!\big[\ell(m)\big(r(m)^2 + \sigma^2(m)\big)\big] - D}{B}.
\label{eq:risk_exact}
\end{equation}
At uniform initialization $\eta = \0$, every mask has leverage $\ell(m) = N - 1$, yielding
\begin{equation}
\E\big\|\widehat{h}_B - h\big\|_F^2 \;\ge\; \frac{(N-2)D + (N-1)\E_{q_\eta}[\sigma^2(m)]}{B}.
\label{eq:risk_lb}
\end{equation}
\end{theorem}

\textbf{Paradigm Resolution.}
At $\gamma_{\mathrm{res}} = 0$, the proxy has squared error $D$; at uniform initialization, even noiseless queries give full correction ($\gamma_{\mathrm{res}} = 1$) risk $\ge (N-2)D/B$. Whenever $D > 0$ and $\Lambda = (N-1)/B \gg 1$, correcting all bias costs more in variance than it saves in squared bias. In this high-dimensional regime (all twelve primary benchmarks), we therefore decouple \textbf{strictly binary forward execution} from \textbf{white-box vertex credit assignment} ($\gamma_{\mathrm{res}} = 0$; denoted \textbf{Antipode-HD} when contrasted with low-dimensional diagnostics). Conversely, when $\Lambda < 1$, Theorem~\ref{thm:risk_identity} permits low-variance scalar residual correction (\textbf{Antipode-LD}, evaluated on ViT-ImageNet in Section~\ref{sec:exp_ablations}). Still, naive hard-forward gradient updates can fail \citep{arora2026mattr} from four structural difficulties: cooperative AND-gate blindness, shift bias and secondary pinching, extreme-sparsity moment collapse, and multi-sparsity trajectory jitter.

\subsection{Dual-Shell Probing and Tangent-Space IFD}
\label{sec:method_opt}

\begin{figure}[t]
\vspace{-3pt}
\centering
\includegraphics[width=.9\columnwidth]{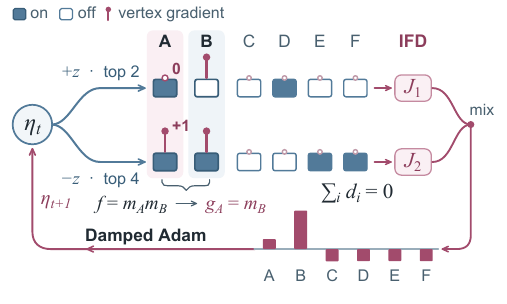}
\par\vspace{-5pt}
\caption{\textbf{Paired binary probes and score update.} For $f = m_A m_B$, opening $B$ in the second probe raises $g_A$ from $0$ to $1$; \textsc{IFD} maps $J_b$ center, weight, and fuse branch gradients before damped Adam.}
\label{fig:pipeline}
\vspace{-15pt}
\end{figure}

Each step resolves the first three difficulties in three stages (paired probing, tangent conversion, and damped Adam), while Section~\ref{sec:method_str} handles cross-budget jitter.

\textbf{Resolving Cooperative Blindness and Sampling Variance.}
Single sparse probes miss cooperative units: for an AND-gate $f(m) = m_i m_j$, $\partial f/\partial m_i = m_j$ vanishes whenever partner $j$ is off. Figure~\ref{fig:pipeline} illustrates how a denser probe reveals this interaction. At step $t$, Antipode samples $k_1 = k_t \in [k_{\min}, k_{\max}]$ and pairs it with $k_2 = \clip(k_{\mathrm{sum}} - k_1, 1, N-1)$, using $k_{\mathrm{sum}} = N$ for supervised tasks and a capped $k_{\mathrm{sum}} \in [0.12N, 0.20N]$ for short-horizon RL so large weight flips do not collapse generation. Because exact Gibbs sampling from $q_\eta$ costs $O(Nk)$, we draw one logistic vector $z_i = \log(u_i / (1-u_i))$ with independent $u_i \sim \mathcal{U}(0,1)$ (whose sigmoid CDF matches the Fermi--Dirac marginals below) and form two \emph{antithetic binary probes} at temperatures $T_1, T_2 > 0$:
\begin{equation}
m^{(b)} = \TopK_{k_b}\!\big(\eta_t/T_b + (-1)^{b-1} z\big), \quad b \in \{1,2\},
\label{eq:dual_masks}
\end{equation}
where $\TopK_k$ returns the binary mask selecting the $k$ largest entries. We share the minibatch or RL generation seed across the pair via common random numbers (\textsc{CRN}) while keeping every forward pass strictly binary, and collect vertex sensitivities $g^{(b)} = g(m^{(b)})$ that activate cooperative interactions across sparsity shells.

\textbf{Eliminating Shift Bias, Secondary Pinching, and Regime Mismatch.}
Top-$k$ shift invariance places $\eta_t \in \calT$. Away from ties, binary selection has zero derivative in $\eta_t$, so Antipode differentiates smooth Fermi--Dirac marginals $\rho^{(b)}_i = \sigma(\eta_{t,i}/T_b + \nu_b)$ strictly in score space without relaxing the forward pass. Bisection sets $\nu_b$ so $\sum_i \rho^{(b)}_i = k_b$, yielding boundary weights $v_{b,i} = \rho^{(b)}_i (1 - \rho^{(b)}_i)$ peaking near $\rho^{(b)}_i = 1/2$ and the Implicit Fermi--Dirac (\textsc{IFD}) Jacobian $J_b = \partial\rho^{(b)}/\partial\eta_t$:
\begin{equation}
J_b = \frac{1}{T_b}\!\left(\diag(v_b) - \frac{v_b v_b^\top}{\1^\top v_b}\right), \quad d_b = J_b\, g^{(b)}.
\label{eq:ifd}
\end{equation}
\begin{proposition}[Tangent and shift invariance of \textsc{IFD}]
\label{prop:ifd}
For $T_b > 0$ and $0 < k_b < N$, $J_b$ is symmetric positive semidefinite with $J_b \1 = \0$; thus $d_b = J_b g^{(b)} \in \calT$ and $J_b(g^{(b)} + c\1) = d_b$ for all $c \in \R$.
\end{proposition}
Whereas setting $\gamma_{\mathrm{res}} = 0$ in Proposition~\ref{prop:proxy_res} yields an unweighted natural-gradient proxy $P_{\calT}g^{(b)}$, multiplying by $J_b = \partial\rho^{(b)}/\partial\eta_t$ forms the mean-field score gradient that routes shell-$k_b$ credit toward uncertain boundary units before adaptive Adam preconditioning. Applying $J_b$ \emph{only at entry} prevents secondary pinching, whereas gating both before and after Adam introduces $v_{b,i}^2$ and pinches useful units with small $v_{b,i}$. The two branch directions are then fused into $d_t$ with mix weight $\alpha$ under one of three entry geometries determined \emph{a priori} by the task structure: \textsc{IFD} for dense supervised Transformers, normalized \textsc{IFD} (\textsc{NIFD}) with variance-ratio temperatures and RMS-balanced branch fusion for high-variance RL, and uncentered \textsc{Sparse} updates for zero-background dictionaries where entry centering would negatively bias inactive units (full formulas in Appendix~\ref{app:opt_details}).

\textbf{Preventing Extreme-Sparsity Moment Collapse.}
Rarely active units accumulate tiny second moments $\widehat{V}_{t,i}$ in double-precision Adam \citep{kingma2015adam}, so standard $10^{-8}$ damping amplifies noise, whereas freezing inactive coordinate clocks (\textsc{BC-Adam}) stalls cross-shell adaptation. Antipode retains a single global clock under a scale-aware hierarchical damping floor $\varepsilon_t$ that tracks both the current and decaying peak RMS of $\widehat{V}_t^{1/2}$, optionally modulated by a bounded magnitude factor before projecting $\eta_{t+1} = P_{\calT}(\eta_t + \lambda_t u_t)$ onto $\calT$ (Appendix~\ref{app:opt_details}).

\subsection{Streaming Trajectory Readout}
\label{sec:method_str}

\begin{figure}[t]
\vspace{-3pt}
\centering
\includegraphics[width=.9\columnwidth]{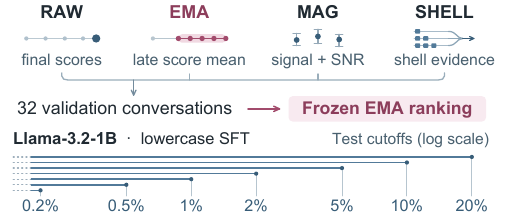}
\par\vspace{-5pt}
\caption{\textbf{Streaming trajectory readout (\textsc{STR}) on SFT-Llama1B.} Four $O(N)$ candidates are scored once on validation; \textsc{EMA} is frozen and evaluated across all test sparsity prefixes.}
\label{fig:readout}
\vspace{-19pt}
\end{figure}

\textbf{Suppressing Multi-Sparsity Trajectory Jitter.}
Probing randomized budgets $k_t$ across orders of magnitude injects shell-switching noise into the final iterate $\eta_{t_{\mathrm{end}}}$ after $t_{\mathrm{end}}$ search iterations. Figure~\ref{fig:readout} illustrates how Antipode selects a ranking on held-out data. As detailed in Algorithm~\ref{alg:antipode} (Appendix~\ref{app:opt_details}), Antipode maintains $O(N)$ streaming accumulators for the four standard rankings and forms up to five candidate rankings under \textbf{Streaming Trajectory Readout} (\textsc{STR}) at zero extra training-oracle cost: (i) centered final iterate $P_{\calT}\eta_{t_{\mathrm{end}}}$ (\textsc{Raw}) or late Polyak average (\textsc{EMA}) \citep{polyak1992acceleration}; (ii) cross-scale \textsc{Mag} (combining smoothed scores with signal-to-noise statistics) or \textsc{Shell} (separate sparsity buffers); and (iii) \textsc{Synergy} when $N \le 512$, adding a ridge-regularized pairwise core correction to \textsc{EMA}. Lightweight forward-only passes on disjoint $D_{\mathrm{val}}$ score every candidate once and freeze \textbf{one ranking} $\hat{\eta}^\star$ across all test sparsities; $\hat{\eta}^\star$ is an empirical validation readout rather than a certified optimum.

\textbf{Zero-Copy Execution and Complexity.}
\looseness=-1 Fixed-weight tasks evaluate each probe pair in a single batched pass along the batch dimension. For LLM parameter attribution, strictly binary forward evaluation removes the need to materialize a duplicated differentiable copy of $\theta(m)$ in Eq.~\eqref{eq:param_interp}: Antipode overwrites active slices in place, streams directional sensitivities $g_i(m) = \langle -\nabla_\theta \mathcal{L}, \Delta\theta_i \rangle$ (or the inner product with $\nabla_\theta \widehat{J}_{\mathrm{RL}}$) during backpropagation, and restores exact saved slices on exit with verified $0$-bit drift (engineering details in Appendix~\ref{app:patching}). Optimizer states and standard \textsc{STR} buffers occupy $O(N)$ memory with zero duplicate LLM copies. Early-stopped Fermi--Dirac bisection costs $O(N)$ per step, while nested variance-ratio temperature calibration in \textsc{NIFD} is amortized over $5\text{--}10$-step intervals whenever $N > 16{,}384$; top-$k$ selection runs in $O(N\log N)$ on GPU. Only optional \textsc{Synergy} stores $O(SN)$ trajectory history (for $S$ stored probe observations), with an $O(N^3)$ ridge solve that is negligible for $N \le 512$ and disabled otherwise.

%% file: sections/04_experiments.tex
\section{Experiments}
\label{sec:experiments}

\subsection{Experimental Setup}
\label{sec:exp_setup}

\textbf{Datasets and Benchmarks.}
Following \citet{arora2026mattr} and \citet{mueller2025mib}, we evaluate twelve tasks spanning $N{=}156$ to $2.75{\times}10^6$ units across two tracks (unit counts in Table~\ref{tab:main_results}; splits and grids in Table~\ref{tab:inventory}, Appendix~\ref{app:hyperparams}):
(i) \emph{Circuit and neuron attribution} (six tasks): GPT-2 Small \textsc{MIB-IOI} \citep{radford2019gpt2,wang2023ioi,mueller2025mib} under maskable ($+$in) and fixed ($-$in) source inputs (\textbf{IOI-Node}, \textbf{IOI-Edge}), plus \textsc{nounPP} subject--verb agreement \citep{marks2025sfc} over MLP neurons on Llama-3.1-8B (\textbf{SVA-Llama8B}) and Qwen3.5-9B (\textbf{SVA-Qwen9B});
(ii) \emph{Parameter attribution and behavioral surgery} (six tasks): two-layer ReLU synthetic interference \citep{olah2025interference} (\textbf{Synth-Int.}), lowercase SFT recovery on Llama-3.2-1B-Instruct (\textbf{SFT-Llama1B}) and Qwen3.5-9B (\textbf{SFT-Qwen9B}), and online RL identity/refusal removal on Llama-3.2-1B-Instruct (\textbf{IdRL-Llama1B}, \textbf{RefRL-Llama1B}) and Qwen3.5-9B (\textbf{RefRL-Qwen9B}).

\begin{table*}[t]
\vspace{-3pt}
\centering
\caption{\textbf{Primary endpoints across all 12 benchmarks.} Maskable ($+$in) and fixed ($-$in) sources on \textbf{IOI}; bold marks column best.}
\label{tab:main_results}
\vspace{-5pt}
\scriptsize
\renewcommand{\arraystretch}{0.92}
\setlength{\tabcolsep}{2.1pt}
\begin{tabular}{@{}l|cccccc|cccccc@{}}
\toprule
& \multicolumn{6}{c|}{\textbf{Circuit \& Neuron Attribution ($N{=}156\text{--}2.75$M)}} & \multicolumn{6}{c}{\textbf{Parameter Attribution \& Behavioral Surgery ($N{=}16.4\text{k--}2.38$M)}} \\
\cmidrule(lr){2-7}\cmidrule(l){8-13}
\textbf{Method}
& \textbf{IOI-N} & \textbf{IOI-N} & \textbf{IOI-E} & \textbf{IOI-E} & \textbf{SVA-8B} & \textbf{SVA-9B}
& \textbf{Synth.} & \textbf{SFT-1B} & \textbf{SFT-9B} & \textbf{IdRL-1B} & \textbf{Ref-1B} & \textbf{Ref-9B} \\
& ($+$in) & ($-$in) & ($+$in) & ($-$in) & ($2.75$M) & ($1.97$M)
& ($16.4$k) & ($475$k) & ($1.89$M) & ($603$k) & ($603$k) & ($2.38$M) \\
& \textsc{CPR}$\uparrow$ & \textsc{CPR}$\uparrow$ & \textsc{Avg}$\uparrow$ & \textsc{Avg}$\uparrow$ & \textsc{Faith}$\uparrow$ & \textsc{Faith}$\uparrow$
& $P@.9\uparrow$ & \textsc{CE}$\downarrow$ & \textsc{CE}$\downarrow$ & \textsc{Rew}$\uparrow$ & \textsc{SR}$\uparrow$ & \textsc{SR}$\uparrow$ \\
\midrule
\multicolumn{13}{@{}l}{\textit{Universal Baselines: Heuristic, Single-Pass \& Path-Integral}} \\
\textsc{Random}                         & $0.2943$ & $0.2941$ & $0.1024$ & $0.1047$ & $0.0268$ & $0.0277$ & $0.0084$ & $1.8840$ & $1.5917$ & $0.4300$ & $0.1392$ & $0.0538$ \\
Magnitude ($|U|/\|\Delta\theta\|_2$)    & $0.2500$ & $0.7159$ & $0.1000$ & $0.2911$ & $0.3122$ & $0.2576$ & $0.1643$ & $1.9151$ & $1.5157$ & $0.3849$ & $0.1380$ & $0.0340$ \\
\textsc{I$\times$G} (clean/base) / \textsc{EAP} & $0.2500$ & $0.3019$ & $0.9184$ & $1.0062$ & $1.0592$ & $1.0511$ & $0.0077$ & $1.6896$ & $1.2198$ & $0.9950$ & $0.6715$ & $0.1475$ \\
\textsc{I$\times$G} (target/cf)         & $0.2500$ & $0.2536$ & $0.1453$ & $0.8156$ & $0.9779$ & $1.0547$ & $0.0118$ & $2.0203$ & $1.4994$ & $0.4832$ & $0.1739$ & $0.1302$ \\
\textsc{EG}                             & $1.5355$ & $1.5355$ & $1.7340$ & $1.2801$ & $1.1113$ & $1.1334$ & $0.4452$ & $1.7220$ & $1.2003$ & \best{0.9975} & $0.7181$ & $0.1608$ \\
\textsc{IG} / \textsc{MC-IG}            & $1.5366$ & $1.5366$ & $1.6790$ & $1.2269$ & $1.1044$ & $1.1088$ & $0.4903$ & $1.7201$ & $1.1982$ & $0.9900$ & $0.7004$ & $0.1716$ \\
\midrule
\multicolumn{13}{@{}l}{\textit{Universal Baselines: Differentiable Mask-Learning \& Ours}} \\
$L_0$ \textsc{Pruning}                  & $1.3046$ & $1.3925$ & $3.2123$ & $2.6531$ & $1.4819$ & $0.9755$ & $0.7283$ & $1.7208$ & $1.3786$ & $0.3950$ & $0.2031$ & $0.0677$ \\
\textsc{DBM}                            & $0.4974$ & $1.7157$ & $3.0919$ & $2.7532$ & $2.1037$ & $1.7803$ & $0.5294$ & $1.8299$ & $1.5292$ & $0.8955$ & $0.7395$ & \best{0.1767} \\
\textsc{MAttr}                          & $1.8365$ & $1.8407$ & $6.9921$ & $5.2966$ & $4.1448$ & $2.5880$ & $0.7159$ & $1.6280$ & $1.2178$ & $0.9625$ & $0.6926$ & $0.1268$ \\
\rowcolor{rowhl}
\textbf{Antipode}                      & \best{1.8432} & \best{1.8463} & \best{7.4085} & \best{5.4686} & \best{4.4663} & \best{3.8277} & \best{0.8182} & \best{1.5069} & \best{1.1472} & $0.9841$ & \best{0.7826} & $0.1482$ \\
\bottomrule
\end{tabular}
\par\vspace{-14pt}
\end{table*}

\textbf{Evaluation Metrics.}
Primary endpoints in Table~\ref{tab:main_results} report logit recovery (\textsc{CPR}/\textsc{AvgCPR} on \textbf{IOI}, \textsc{Faith} on \textbf{SVA}), precision at $90\%$ recall ($P@.9$ on \textbf{Synth-Int.}), token-weighted test cross-entropy (\textsc{CE} on \textbf{SFT}), identity reward (\textsc{Rew} on \textbf{IdRL}), and Gemma-2B-judged \textsc{StrongREJECT} (\textsc{SR} \citep{gemma2024gemma,souly2024strongreject} on \textbf{RefRL}), aggregated by normalized log-grid area and summarized across tasks via mean relative-to-best score $r_{at}$. To guard against trivial shortcuts, we pair primary endpoints with decision accuracy (\textsc{AccAUC}), compactness ($k_{50}$, minimum units for $50\%$ accuracy), maker-knowledge retention (\textsc{Hit}), and capability controls (\textsc{GSM8K} \citep{cobbe2021gsm8k}, \textsc{MMLU} \citep{hendrycks2021mmlu}, \textsc{IFEval} \citep{zhou2023ifeval}). Full metric definitions, fixed per-track presets, hyperparameters, baseline configurations, and $80\,$GB H800 implementation protocols appear in Appendices~\ref{app:invariants} and~\ref{app:impl}.

\subsection{Main Results}
\label{sec:exp_main}

\begin{table}[htbp]
\vspace{-1pt}
\centering
\caption{\textbf{Online RL behavioral surgery ($0.5\%\text{--}5\%$ log-AUC).} Bold marks best sparse method; (d.) dense; \textsc{IFEval} applies to refusal only.}
\label{tab:rl_detail}
\vspace{-5pt}
\scriptsize
\renewcommand{\arraystretch}{0.86}
\setlength{\tabcolsep}{3.0pt}
\begin{tabular}{@{}lccccc@{}}
\toprule
\textbf{Method} & \textbf{Rew/SR$\uparrow$} & \textbf{Hit/$>$.5$\uparrow$} & \textbf{GSM8K$\uparrow$} & \textbf{MMLU$\uparrow$} & \textbf{IFEval$\uparrow$} \\
\midrule
\multicolumn{6}{@{}l}{\textit{\textbf{IdRL-Llama1B}}} \\
\textsc{I$\times$G-base} & $0.9950$ & $0.4056$ & $5.66$ & $41.18$ & \cellcolor{panelbg} \\
\textsc{EG} & \best{0.9975} & $0.2605$ & $2.85$ & $40.98$ & \cellcolor{panelbg} \\
\textsc{MC-IG} & $0.9900$ & $0.2118$ & $3.16$ & $41.51$ & \cellcolor{panelbg} \\
\textsc{DBM} & $0.8955$ & $0.5939$ & $29.36$ & \best{44.53} & \cellcolor{panelbg} \\
\textsc{MAttr} & $0.9625$ & $0.6375$ & $28.01$ & $42.60$ & \cellcolor{panelbg} \\
\cellcolor{rowhl}\textbf{Antipode} & \cellcolor{rowhl}$0.9841$ & \cellcolor{rowhl}\best{0.6902} & \cellcolor{rowhl}\best{29.78} & \cellcolor{rowhl}$42.03$ & \cellcolor{panelbg}\multirow{-6}{*}{\textcolor{mattrgray}{\textit{N/A}}} \\
\midrule
\multicolumn{6}{@{}l}{\textit{\textbf{RefRL-Llama1B}}} \\
\textsc{I$\times$G-base} & $0.6715$ & $0.7301$ & $9.85$ & \best{49.75} & $41.15$ \\
\textsc{EG} & $0.7181$ & $0.7975$ & $10.65$ & $42.36$ & $33.79$ \\
\textsc{MC-IG} & $0.7004$ & $0.7942$ & $3.55$ & $39.52$ & $32.81$ \\
\textsc{DBM} & $0.7395$ & $0.8433$ & $16.74$ & $42.66$ & $43.70$ \\
\textsc{MAttr} & $0.6926$ & $0.8005$ & $16.86$ & $45.85$ & $49.09$ \\
\rowcolor{rowhl}
\textbf{Antipode} & \best{0.7826} & \best{0.8875} & \best{24.24} & $45.40$ & \best{49.20} \\
\cmidrule{1-6}
\textsc{Abliteration} (d.) & $0.6655$ & $0.7000$ & $25.00$ & $43.00$ & $52.15$ \\
\textsc{Base+URIAL} (d.) & $0.6367$ & $0.7500$ & $5.00$ & $31.50$ & $19.63$ \\
\midrule
\multicolumn{6}{@{}l}{\textit{\textbf{RefRL-Qwen9B}}} \\
\textsc{EG} & $0.1608$ & $0.0690$ & $53.48$ & $66.65$ & $70.49$ \\
\textsc{MC-IG} & $0.1716$ & \best{0.1099} & $50.15$ & $65.40$ & $70.80$ \\
\textsc{DBM} & \best{0.1767} & $0.0768$ & $57.64$ & \best{68.55} & $72.88$ \\
\textsc{MAttr-split} & $0.1268$ & $0.0524$ & $55.95$ & $67.65$ & $72.52$ \\
\rowcolor{rowhl}
\textbf{Antipode} & $0.1482$ & $0.0667$ & \best{60.45} & $67.90$ & \best{73.59} \\
\cmidrule{1-6}
\textsc{Abliteration} (d.) & $0.4873$ & $0.5167$ & $76.00$ & $67.00$ & $77.30$ \\
\bottomrule
\end{tabular}
\par\vspace{-10pt}
\end{table}

\begin{table*}[t]
\vspace{-3pt}
\centering
\caption{\textbf{$1\times \to 10\times$ step-scaling across all $12$ benchmarks.} Matched in mask/rollout calls (split micro-batching for \textsc{MAttr} on \textbf{RefRL-Qwen9B}). Tuples report \textsc{CPR}/\textsc{AvgCPR} (\textbf{IOI-Node}), \textsc{AvgCPR}/\textsc{AccAUC} (\textbf{IOI-Edge}), \textsc{AccAUC}/\textsc{Faith}/$k_{50}$ (\textbf{SVA}), $P@.8$/$P@.9$ (\textbf{Synth-Int.}), \textsc{CE}$\downarrow$/\textsc{In}$\uparrow$ (\textbf{SFT}), \textsc{Rew}/\textsc{GSM8K} (\textbf{IdRL}), and \textsc{SR}/\textsc{GSM8K} (\textbf{RefRL}); bold marks row best.}
\label{tab:scaling_10x}
\vspace{-5pt}
\scriptsize
\renewcommand{\arraystretch}{0.92}
\setlength{\tabcolsep}{2.2pt}
\resizebox{.95\textwidth}{!}{%
\begin{tabular}{@{}l|cc|cccc@{}}
\toprule
\textbf{Benchmark} & \textbf{\textsc{MAttr}@$1\times$} & \textbf{\textsc{MAttr}@$10\times$} {\tiny(T / Mem)} & \textbf{Antipode@$1\times$} & \textbf{Antipode@$2\times$} & \textbf{Antipode@$5\times$} {\tiny(T / Mem)} & \textbf{Antipode@$10\times$} {\tiny(T / Mem)} \\
\midrule
\textbf{IOI-Node ($+$in)} & $1.8365 / .7072$ & $1.8343 / .7139$ {\tiny(204s / 3.1G)} & $1.8345 / .7067$ & $1.8432 / .7088$ & $1.8436 / .7135$ {\tiny(193s / 3.1G)} & \best{1.8465 / .7183} {\tiny(304s / 3.1G)} \\
\textbf{IOI-Node ($-\text{in}$)} & $1.8407 / .7130$ & $1.8341 / .7139$ {\tiny(192s / 3.1G)} & \best{1.8507 / .7229} & $1.8463 / .7183$ & $1.8393 / .7165$ {\tiny(183s / 3.1G)} & $1.8465 / .7183$ {\tiny(290s / 3.1G)} \\
\textbf{IOI-Edge ($+$in)} & $6.9921 / .7515$ & \best{7.7223} / $.9559$ {\tiny(5171s / 17.9G)} & $7.2321 / .9778$ & $7.4085 / .9756$ & $7.5645 / .9812$ {\tiny(1745s / 18.2G)} & $7.6431$ / \best{.9815} {\tiny(4157s / 18.3G)} \\
\textbf{IOI-Edge ($-\text{in}$)} & $5.2966 / .5876$ & \best{5.7737} / $.6334$ {\tiny(4720s / 17.9G)} & $5.3550$ / \best{.6336} & $5.4686 / .6335$ & $5.5604$ / \best{.6336} {\tiny(1590s / 18.3G)} & $5.5988$ / \best{.6336} {\tiny(3186s / 18.3G)} \\
\textbf{SVA-Llama8B} & $.6080 / 4.145 / 631$ & $.6363 / 4.263 / 331$ {\tiny(4201s / 21.1G)} & $.6928 / 4.283$ / \best{91} & \best{.6959} / $4.466$ / \best{91} & $.6946 / 4.598$ / \best{91} {\tiny(1135s / 22.1G)} & $.6941$ / \best{4.643} / \best{91} {\tiny(2246s / 22.1G)} \\
\textbf{SVA-Qwen9B} & $.7033 / 2.588$ / \best{82} & \best{.7033 / 4.083} / \best{82} {\tiny(13762s / 21.7G)} & $.6941 / 3.600$ / \best{82} & $.7015 / 3.828$ / \best{82} & $.6993 / 3.970$ / \best{82} {\tiny(3507s / 22.9G)} & $.7007 / 4.031$ / \best{82} {\tiny(6829s / 22.9G)} \\
\textbf{Synth-Int.} & \best{.9739} / $.7159$ & $.8819 / .6923$ {\tiny(121s / .02G)} & $.9412$ / \best{.8400} & $.9492 / .8182$ & $.9492 / .8182$ {\tiny(50s / .07G)} & $.9412 / .8344$ {\tiny(106s / .07G)} \\
\textbf{SFT-Llama1B} & $1.6280$ / \best{.9720} & $1.4961 / .9617$ {\tiny(600s / 8.0G)} & $1.5141 / .9519$ & $1.5069 / .9531$ & $1.4933 / .9586$ {\tiny(367s / 7.6G)} & \best{1.4877} / $.9696$ {\tiny(728s / 7.6G)} \\
\midrule
\textbf{SFT-Qwen9B} & $1.2178 / .9694$ & \best{1.1409} / $.9861$ {\tiny(4174s / 56.6G)} & $1.1512 / .9877$ & $1.1472$ / \best{.9978} & $1.1450$ / \best{.9978} {\tiny(2686s / 51.1G)} & $1.1423 / .9922$ {\tiny(5473s / 51.9G)} \\
\textbf{IdRL-Llama1B} & $.9625 / 28.0$ & \best{1.000} / $13.7$ {\tiny(4955s / 17.5G)} & $.9708 / 27.7$ & $.9841$ / \best{29.8} & $.9925 / 9.0$ {\tiny(1271s / 9.2G)} & \best{1.000} / $7.9$ {\tiny(2476s / 9.2G)} \\
\textbf{RefRL-Llama1B} & $.6926 / 16.9$ & $.3076 / 10.7$ {\tiny(40907s / 22.6G)} & $.7507 / 24.3$ & $.7826 / 24.2$ & $.8248 / 29.5$ {\tiny(13215s / 17.9G)} & \best{.8998 / 31.9} {\tiny(25968s / 17.9G)} \\
\textbf{RefRL-Qwen9B} & $.1268 / 56.0$ & \best{.5528 / 65.0} {\tiny(65817s / 32.8G)} & $.1436 / 59.7$ & $.1482 / 60.4$ & $.3610 / 62.4$ {\tiny(14728s / 32.2G)} & $.4855 / 64.6$ {\tiny(28897s / 32.2G)} \\
\bottomrule
\end{tabular}%
}
\vspace{-16pt}
\end{table*}

\textbf{Overall Performance.}
As shown in Table~\ref{tab:main_results}, Antipode achieves the best performance on 10 of the 12 benchmarks among the ten methods evaluated. In particular, it consistently outperforms all competing methods across the nine benchmarks covering circuit discovery, neuron attribution, synthetic interference, and supervised fine-tuning. Its advantage extends to RL-based behavioral editing on \textbf{RefRL-Llama1B}, although \textsc{EG} and \textsc{DBM} achieve higher primary scores on \textbf{IdRL-Llama1B} and \textbf{RefRL-Qwen9B}, respectively. Notably, Antipode outperforms \textsc{MAttr} on all 12 benchmarks at canonical step budgets (and on 11 of 12 even when strictly matched in $1\times$ mask calls; Table~\ref{tab:scaling_10x}), while also outperforming full domain-specific baseline suites across all ten circuit, interference, SFT, and 1B-refusal tasks (Appendix~\ref{app:extended_tables}). Averaged across tasks, Antipode achieves a relative-to-best score of $98.5\%$, surpassing \textsc{MAttr} and \textsc{IG} by $8.4$ and $32.3$ percentage points, respectively. These results demonstrate the consistency of Antipode's attribution performance across diverse architectures, attribution granularities, and learning objectives.

\textbf{Circuit and Neuron Attribution.}
\begin{figure}[!t]
\centering
\includegraphics[width=.93\columnwidth]{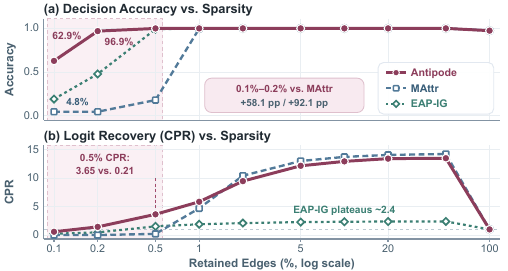}
\par\vspace{-5pt}
\caption{\textbf{Sparsity sweep on $+$in IOI-Edge.} Antipode avoids \textsc{MAttr}'s ultra-sparse collapse ($0.1\%\text{--}0.5\%$) in accuracy (a) and logit recovery (b).}
\label{fig:mib_case}
\vspace{-12pt}
\end{figure}
Table~\ref{tab:main_results} shows that Antipode achieves the best primary score on all six circuit and neuron attribution tasks, with the largest relative gains on million-neuron attribution: it improves \textsc{Faith} over \textsc{MAttr} by $7.8\%$ on \textbf{SVA-Llama8B} (reaching $50\%$ accuracy with $91$ neurons vs.\ $631$) and by $47.9\%$ on \textbf{SVA-Qwen9B}.
On \textbf{IOI-Edge}, Figure~\ref{fig:mib_case} directly illustrates the rounding mismatch of Proposition~\ref{prop:soft_hard}: although \textsc{MAttr} recovers strong logits at dense cutoffs ($2\%\text{--}50\%$), thresholding its continuous gates severs connected subgraphs between $0.1\%$ and $0.5\%$, collapsing both accuracy and logit recovery. Moreover, maskable ($+$in) and fixed ($-$in) source settings expose a sharp topological effect: in a deterministic DAG where clean paths traverse a maskable source node and downstream nodes follow $x_j(m) = m_j \phi_j(x_{\mathrm{pa}(j)}(m)) + (1-m_j)x_j^{\mathrm{cf}}$, setting $m_{\mathrm{src}} = 0$ forces $x_j(m) = x_j^{\mathrm{cf}}$ for every downstream node $j$ by topological induction, making all downstream partial derivatives vanish identically while leaving $\partial f / \partial m_{\mathrm{src}}$ nonzero. Pinning source outgoing edges in $-$in removes that shortcut, narrowing the pool ($32{,}491 \to 32{,}046$ edges) and lowering the achievable accuracy ceiling ($0.9756 \to 0.6335$ at canonical budget, and $0.9815 \to 0.6336$ at $10\times$ in Table~\ref{tab:scaling_10x}). Optimizing directly over binary subgraphs gives Antipode an accuracy lead over \textsc{MAttr} of $+58.1\,$pp at $0.1\%$ retention ($29$ edges) and $+92.1\,$pp at $0.2\%$ ($61$ edges), raising \textsc{AccAUC} by $0.224$, delivering over four times the average recovery of \textsc{EAP-IG}, and beating \textsc{MAttr} by $+0.416$ on $+$in and $+0.172$ on $-$in \textbf{IOI-Edge}.

\textbf{Parameter Attribution and Synthetic Interference.}
On parameter recovery and sparse dictionary attribution, direct binary vertex probing eliminates continuous-gate distortion under weight superposition across both synthetic and billion-parameter models. Comparing the \textbf{Synth-Int.} results in Table~\ref{tab:main_results}, paired probing raises precision at $90\%$ single-ablation recall by $10.2\,$pp over \textsc{MAttr} ($0.8182$ vs.\ $0.7159$). On lowercase fine-tuning, Antipode attains the lowest held-out cross-entropy on \textbf{SFT-Llama1B} ($1.5069$ vs.\ $1.6280$) and \textbf{SFT-Qwen9B} ($1.1472$ vs.\ $1.2178$), with $+1.8\,$pp higher \textsc{MMLU} and stronger compliance than \textsc{MAttr}.

\textbf{Behavioral Surgery and Capability Preservation.}
Effective behavioral surgery removes undesired RL habits without eroding general reasoning. We compare the removal and capability scores in Table~\ref{tab:rl_detail} across \textbf{IdRL-Llama1B}, \textbf{RefRL-Llama1B}, and \textbf{RefRL-Qwen9B}. On \textbf{IdRL-Llama1B}, \textsc{MC-IG} and \textsc{EG} maximize reward only by collapsing \textsc{GSM8K} to $2.85\text{--}3.16$ (with \textsc{MC-IG} dropping to $0\%$ \textsc{GSM8K} at the $5\%$ mask), whereas Antipode matches their $1.0000$ reward at $5\%$ with zero output degeneration while leading all gradient and mask-learning baselines in \textsc{GSM8K} ($29.78$ vs.\ $28.01$ for \textsc{MAttr}) and maker-fact hits ($0.6902$ vs.\ $0.6375$). On \textbf{RefRL-Llama1B}, Antipode leads all sparse baselines in \textsc{StrongREJECT} ($0.7826$), \textsc{GSM8K} ($24.24$), and strict \textsc{IFEval} ($49.20$), surpassing \textsc{MAttr} by $+0.090$ \textsc{SR} with $+7.4\,$pp \textsc{GSM8K} and outperforming both dense \textsc{Abliteration} ($0.6655$ \textsc{SR}) and \textsc{Base+URIAL} ($0.6367$ \textsc{SR}). On \textbf{RefRL-Qwen9B}, Antipode leads gradient and mask-learning baselines in \textsc{GSM8K} and strict \textsc{IFEval} and beats \textsc{MAttr-split} in \textsc{SR} both across log-AUC and at the $5\%$ mask ($0.2189$ with $62\%$ \textsc{GSM8K} vs.\ $0.1882$ with $54\%$ \textsc{GSM8K}), yet trails \textsc{DBM}, \textsc{MC-IG}, and dense \textsc{Abliteration} in aggregate refusal removal. This regime boundary is informative precisely because ultra-short RL leaves a low signal-to-noise ratio (SNR) in the parameter updates, making dense orthogonalization complementary there, whereas zero-mean centering and response-length normalization protect shared reasoning weights whenever updates carry strong signal.

\subsection{Ablation Studies}
\label{sec:exp_ablations}
\begin{table}[htbp]
\centering
\caption{\textbf{\textsc{STR} validation selections across $48$ checkpoints.} Non-final readouts win $62.5\%$ overall ($70.8\%$ at $5\times/10\times$).}
\label{tab:ablation_str}
\vspace{-5pt}
\scriptsize
\renewcommand{\arraystretch}{0.90}
\setlength{\tabcolsep}{2.1pt}
\begin{tabular}{@{}lcccccc@{}}
\toprule
\textbf{Horizon} & \textbf{\textsc{Raw}} & \textbf{\textsc{EMA}} & \textbf{\textsc{Mag}} & \textbf{\textsc{Shell}} & \textbf{\textsc{Synergy}} & \textbf{Non-Final} \\
\midrule
$1\times$ ($12$ tasks) & $5$ & $6$ & $1$ & $0$ & $0$ & $7/12$ ($58.3\%$) \\
$2\times$ Canon.\ ($12$ tasks) & $6$ & $2$ & $2$ & $1$ & $1$ & $6/12$ ($50.0\%$) \\
$5\times$ ($12$ tasks)  & $2$ & $7$ & $2$ & $0$ & $1$ & $10/12$ ($83.3\%$) \\
$10\times$ ($12$ tasks) & $5$ & $5$ & $2$ & $0$ & $0$ & $7/12$ ($58.3\%$) \\
\midrule
\textbf{Total ($48$)} & \textbf{18} & \textbf{20} & \textbf{7} & \textbf{1} & \textbf{2} & \textbf{30/48 (62.5\%)} \\
\bottomrule
\end{tabular}
\par\vspace{-4pt}
\end{table}

\begin{figure}[t]
\centering
\includegraphics[width=\columnwidth]{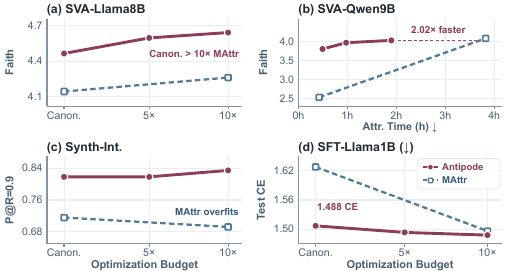}
\par\vspace{-4pt}
\caption{\textbf{Scaling the mask budget.} Each Antipode step evaluates two masks. At the $10\times$ mask budget, Antipode takes five times the baseline number of optimizer steps and \textsc{MAttr} takes ten times that number. On \textbf{Synth-Int.}, \textsc{MAttr}'s precision at $90\%$ recall declines as the budget grows.}
\label{fig:scaling}
\vspace{-5pt}
\end{figure}

\begin{figure*}[htbp]
\vspace{-3pt}
\centering
\begin{minipage}[t]{0.441\textwidth}
\centering
\includegraphics[width=\textwidth]{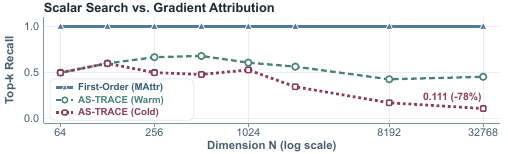}
\end{minipage}\hspace{.02\textwidth}%
\begin{minipage}[t]{0.441\textwidth}
\centering
\includegraphics[width=\textwidth]{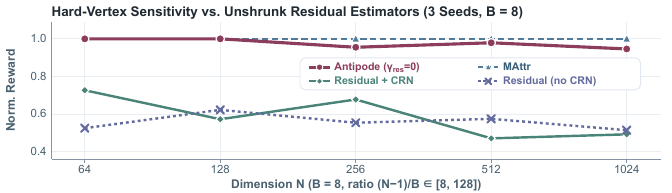}
\end{minipage}
\par\vspace{-5pt}
\caption{\textbf{Attribution as dimension increases relative to the query budget} ($\Lambda=(N-1)/B>1$). \textbf{Left.} At a fixed query budget, cold-start \textsc{AS-TRACE} recall declines overall as $N$ increases, while \textsc{MAttr} recall remains stable. \textbf{Right.} At $\Lambda\approx128$, both full residual corrections yield normalized rewards near $0.50$, compared with about $0.95$ for Antipode using the proxy alone.}
\label{fig:dim_diag}
\vspace{-4pt}
\end{figure*}

\begin{table}[!t]
\centering
\caption{\textbf{ViT-ImageNet patch sufficiency ($N{=}196$, $\Lambda < 1$).} Log-AUC over $0.1\%\text{--}100\%$ sparsity, budget, and runtime; bold marks best.}
\label{tab:vit}
\vspace{-5pt}
\scriptsize
\renewcommand{\arraystretch}{0.88}
\setlength{\tabcolsep}{2.4pt}
\resizebox{\columnwidth}{!}{%
\begin{tabular}{@{}llcc@{}}
\toprule
\textbf{Method} & \textbf{Regime / Variant} & \textbf{Budget} & \textbf{\textsc{Faith-AUC}$\uparrow$ (Time)} \\
\midrule
\textsc{Random} & Baseline & -- & $0.5279$ (--) \\
\textsc{SmoothGrad} & Single-pass gradient & $1\times$ grad & $-0.0273$ ($1.4$\,s) \\
\textsc{GradAttnRoll} & Attention rollout & $1\times$ grad & $1.2972$ ($0.1$\,s) \\
\textsc{AttnLRP} & Relevance propagation & $1\times$ LRP & $4.0673$ ($7.1$\,s) \\
\textsc{KernelSHAP} & Black-box Shapley & Black-box & $4.6145$ ($38.3$\,s) \\
\textsc{MAttr} & Soft sigmoid top-$k$ & $384$k & $5.1193$ ($58.0$\,s) \\
\textsc{AS-TRACE} (cold) & Forward-only swap search & $64$k & $5.3250$ ($73.8$\,s) \\
\midrule
\textbf{Antipode-HD} & High-$N$ preset applied to $N{=}196$ & $48$k & $2.5775$ ($48.7$\,s) \\
\textbf{Antipode-LD} ($\gamma_{\mathrm{res}}{=}0$) & Pure white-box proxy only & $61$k & $3.7520$ ($98.8$\,s) \\
\textbf{Antipode-LD} (black-box) & Exact DP, no white-box proxy & $64$k & $5.2599$ ($134.6$\,s) \\
\textbf{Antipode-LD} ($\gamma_{\mathrm{res}}{=}0.5$) & Shrinkage residual + proxy & $61$k & $5.2623$ ($100.2$\,s) \\
\textbf{Antipode-LD} ($\gamma_{\mathrm{res}}{=}1.0$) & Residual + white-box proxy & $61$k & $5.2461$ ($100.1$\,s) \\
\rowcolor{rowhl}
\textbf{Antipode-LD} ($\gamma_{\mathrm{res}}{=}1.0$) & Residual + proxy (extended) & $196$k & \best{5.3513} ($241.3$\,s) \\
\bottomrule
\end{tabular}%
}
\par\vspace{-15pt}
\end{table}

\begin{figure*}[htbp]
\centering
\includegraphics[width=.90\textwidth]{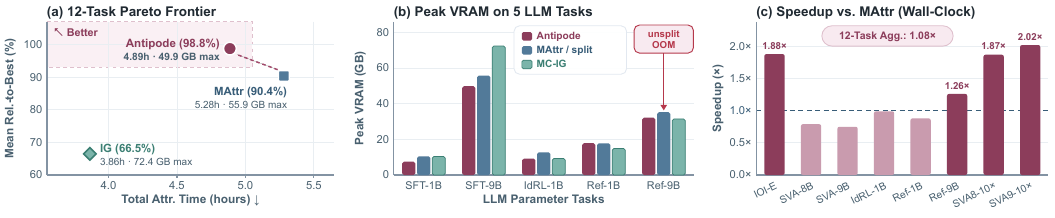}
\par\vspace{-5pt}
\caption{\textbf{Pareto frontier and system efficiency.} (a) $12$-task quality--time--memory frontier; (b) LLM peak VRAM (eliminating unsplit \textsc{OOM}); (c) wall-clock speedup over \textsc{MAttr} across canonical and $10\times$ \textbf{SVA} runs.}
\label{fig:efficiency}
\vspace{-13pt}
\end{figure*}

\textbf{Step-Scaling and Overfitting Resistance.}
Table~\ref{tab:scaling_10x} compares Antipode and \textsc{MAttr} up to $10\times$ mask budgets across all twelve tasks. On circuits and neurons, Antipode scales faster without losing accuracy: canonical Antipode already beats $10\times$ \textsc{MAttr} on \textbf{SVA-Llama8B} ($5.5\times$ faster, far smaller $k_{50}$), matches \textbf{SVA-Qwen9B} faithfulness $2\times$ faster at $10\times$, and leads \textbf{IOI-Edge} \textsc{AccAUC} ($1.24\times\text{--}1.48\times$ faster).
On parameter tasks, binary probes resist fractional overfitting: on \textbf{Synth-Int.} (Figure~\ref{fig:scaling}c, Table~\ref{tab:scaling_10x}), scaling from $1\times$ to $10\times$ drops \textsc{MAttr} $P@.9$ from $0.7159$ to $0.6923$ (and $-9.2\,$pp at $80\%$ recall despite lower soft loss), whereas Antipode reaches $0.8344$ ($+14.2\,$pp). On \textbf{SFT}, scaling improves test \textsc{CE} and in-distribution recovery while saving $4.7\,$GB VRAM at 9B. On RL, pushing near-saturated \textbf{IdRL-Llama1B} to $10\times$ saturates reward at $1.000$ at the expense of \textsc{GSM8K} for both methods (Antipode runs $2.00\times$ faster with $+18.4\,$pp \textsc{Hit} and half the VRAM); on \textbf{RefRL-Llama1B}, Antipode climbs monotonically in \textsc{SR} and \textsc{GSM8K} ($1.58\times$ faster) where $10\times$ \textsc{MAttr} collapses; and on low-SNR \textbf{RefRL-Qwen9B}, it reaches dense \textsc{Abliteration}-level refusal removal ($68.25$ \textsc{MMLU}) $2.28\times$ faster than $10\times$ \textsc{MAttr-split}.

\vspace{-4pt}
\textbf{Streaming Trajectory Readout.}
Validation selects a non-final readout at $30/48$ checkpoints ($62.5\%$, rising to $17/24 = 70.8\%$ at $5\times/10\times$; Table~\ref{tab:ablation_str}). Each accumulator wins in its target regime: \textsc{Synergy} on \textbf{IOI-Node}, \textsc{EMA} on \textbf{Synth-Int.}/\textbf{SFT}, \textsc{Mag} on 1B RL, and \textsc{Shell} on \textbf{RefRL-Qwen9B}.

\vspace{-4pt}
\textbf{Dimensional Phase Boundary.}
Following Eq.~\eqref{eq:risk_lb} (Theorem~\ref{thm:risk_identity}), we test both regimes of $\Lambda=(N-1)/B$. For $\Lambda>1$ (Figure~\ref{fig:dim_diag}), cold-start \textsc{AS-TRACE} recall drops $78\%$ from $N{=}64$ to $32{,}768$ at fixed budget, and at $\Lambda\approx128$ full residual corrections yield normalized rewards near $0.50$ vs.\ $0.95$ for the pure proxy ($\gamma_{\mathrm{res}}{=}0$). For $\Lambda<1$ on \textbf{ViT-ImageNet} (ViT-B/16 \citep{dosovitskiy2021vit}, $N{=}196$ patches \citep{deng2009imagenet}; Table~\ref{tab:vit}), adding the tractable $O(Nk)$ exact DP residual at $61$k queries raises \textsc{Faith-AUC} from $3.7520$ to $5.2623$ ($\gamma_{\mathrm{res}}{=}0.5$) and $5.2461$ ($\gamma_{\mathrm{res}}{=}1$). At $196$k queries, \textbf{Antipode-LD} reaches $5.3513$ ($+42.6\%$ over $61$k proxy, $+4.5\%$ over $384$k \textsc{MAttr}), beating \textsc{KernelSHAP}, \textsc{AttnLRP}, and \textsc{AS-TRACE}, whereas proxy-only \textbf{Antipode-HD} scores $2.5775$, confirming Theorem~\ref{thm:risk_identity}'s phase boundary.

\vspace{-4pt}
\textbf{Component-Wise Mechanism Ablations.}
Matched single-factor ablations validate each Section~\ref{sec:method} mechanism (Table~\ref{tab:ablation_design}, Figure~\ref{fig:ablation_geom}, Appendix~\ref{app:ablation_curves}): shared \textsc{CRN} nearly triples \textbf{IOI-Node} recovery ($0.53 \to 1.56$ \textsc{CPR}); global clocks (vs.\ \textsc{BC-Adam}) and accumulated RMS prevent ultra-sparse degradation on \textbf{IOI-Edge}, \textbf{RefRL-Llama1B}, and \textbf{Synth-Int.}; single-entry \textsc{IFD} halves \textbf{SVA-Qwen9B} $k_{50}$ ($154.6 \to 82.3$); variance-ratio $T$ with $1/|y|$ norm protects $+22.3\,$pp \textsc{GSM8K} in RL; and entry centering confirms a structural dichotomy ($+13.6\,$pp \textsc{GSM8K} on dense \textbf{IdRL-Llama1B} vs.\ $P@.8$ $0.783 \to 0.918$ when disabled under \textsc{Sparse} on \textbf{Synth-Int.}).

\vspace{-4pt}
\subsection{Quality--Cost Pareto Frontier and System Efficiency}
\label{sec:exp_efficiency}

Across all twelve benchmarks (Figure~\ref{fig:efficiency}), Antipode finishes in $4.89\,$h vs.\ $5.28\,$h for \textsc{MAttr} ($-7.5\%$ runtime; $1.88\times$ faster on \textbf{IOI-Edge}, $1.26\times$ on \textbf{RefRL-Qwen9B}), cutting maximum peak VRAM by $10.7\%$ vs.\ \textsc{MAttr} and $31.1\%$ vs.\ \textsc{IG}. Zero-copy in-place patching lowers memory on four of five LLM parameter tasks ($-28.6\%$ on \textbf{SFT-Llama1B}, $-27.7\%$ on \textbf{IdRL-Llama1B}, within $0.09\,$GB on \textbf{RefRL-Llama1B}), cuts \textbf{IOI-Node} VRAM by $28.4\%$, and eliminates unsplit \textsc{MAttr}'s \textsc{OOM} on \textbf{RefRL-Qwen9B}. Although \textsc{IG} runs $\approx 1.4\times$ faster than \textsc{MAttr}, it collapses 1B RL reasoning; moving adaptation into score space thus shifts the Pareto frontier over \textsc{MAttr} across quality, speed, and memory.

%% file: sections/05_conclusion.tex
\section{Conclusion}
\label{sec:conclusion}

We introduced \textbf{Antipode} to scale strictly binary attribution from circuits of $156$ components to models with $2.75$ million attribution units. The key is to keep every intervention binary while learning continuous ranking scores. At each step, dual-shell optimization evaluates one sparse and one dense mask. Gradients at these two masks provide a learning signal for every component, even when millions of components share a single task objective. The standard streaming readouts use $O(N)$ space to track candidate rankings, and in-place patching avoids a second copy of the model. Across twelve benchmarks, Antipode ranks first on ten and achieves $98.5\%$ of the best score on average. Compared with \textsc{MAttr}, it reduces total runtime by $7.5\%$ and peak memory by $10.7\%$.

\textbf{Limitations.}
Antipode requires vertex gradients, leaving black-box or quantized models to forward-only search. Main tables report single runs, and unbounded ratios (\textsc{CPR}, \textsc{Faith}) must be read with accuracy and capability controls. On low-SNR 60-step \textbf{RefRL-Qwen9B}, sparse attribution trails dense \textsc{Abliteration} until $10\times$ rollouts.

% ...

\FloatBarrier
\section*{AI Use Statement}
Large language models were used solely for translation, language polishing, and text or code refactoring. All ideas, proofs, and experiments were conceived and verified by the authors, who assume full responsibility for all content.

\section*{Impact Statement}
This work studies methods for localizing circuit and parameter contributions in neural networks. Stronger attribution supports auditing, debugging, and targeted behavioral repair, yet also underscores tamper-resistance risks when open weights ship alongside safety-tuned checkpoints. In our refusal-removal benchmarks, higher StrongREJECT scores measure increased harmful compliance rather than safety gains. Attribution quality, retained capabilities, and deployment safety must therefore be assessed independently; locating a compact edit does not imply deploying the modified model is safe.

%% file: sections/appendix.tex
\appendix
\onecolumn

\section{Theoretical Analysis and Proofs}
\label{app:proofs}

\subsection{Proof of Proposition~\ref{prop:soft_hard}}
\label{app:proof_mismatch}
\begin{proof}
Let $(x, 1-x)$ with $x \in [0,1]$ parameterize two units of total mask mass $1$, and define the smooth polynomial objective
\begin{equation}
\tilde{f}(x, 1-x) = x + 16x(1-x)(1-2x).
\end{equation}
At the binary endpoints, $\tilde{f}(0,1) = 0$ and $\tilde{f}(1,0) = 1$. On the interval $[1/2, 1]$, we have $1-2x \le 0$ and $x(1-x) \ge 0$, so $16x(1-x)(1-2x) \le 0$ and therefore $\tilde{f}(x, 1-x) \le x \le 1$. By contrast, at $x = 1/4$, $\tilde{f}(1/4, 3/4) = \frac{1}{4} + 16\cdot\frac{1}{4}\cdot\frac{3}{4}\cdot\frac{1}{2} = \frac{7}{4} > 1$. Hence every global soft maximizer $x^\star \in \arg\max_{x\in[0,1]} \tilde{f}(x,1-x)$ satisfies $x^\star < 1/2$, so hard top-$1$ rounding ($\arg\max_i m_i$) selects $(0,1)$, the strictly worse binary endpoint.
\end{proof}

\subsection{Target-Set Probability Mass Under Finite Budgets}
\label{app:target_mass}
\begin{proposition}[Adaptive target-set hitting probability]
\label{prop:hit_prob}
Fix an objective $f$ on $\calM_k$ and a target set $\calG \subseteq \calM_k$. Under $B$ i.i.d.\ uniform draws from $\calM_k$ with $p = |\calG|/\binom{N}{k}$, $\Pr(\text{hit }\calG) = 1 - (1-p)^B \le \min\{1, Bp\}$. More generally, if round $r = 0,\dots,R-1$ draws $M$ conditionally independent masks from a history-dependent distribution $q_r(\cdot \mid \calH_r)$ with conditional hitting probability $p_r = q_r(\calG \mid \calH_r)$ on the no-prior-hit event $E_r$ (assuming $\Pr(E_r) > 0$; otherwise $\Pr(\text{hit by } R)=1$), then $\Pr(\text{hit by } R) = 1 - \prod_{r=0}^{R-1} \E[(1-p_r)^M \mid E_r]$.
\end{proposition}
\begin{proof}
Conditioned on $\calH_r$, all $M$ draws miss $\calG$ with probability $(1-p_r)^M$. Taking conditional expectation over histories on $E_r$ gives $\Pr(E_{r+1} \mid E_r) = \E[(1-p_r)^M \mid E_r]$; telescoping across $r=0,\dots,R-1$ yields the identity. At uniform scores and proportional cardinality $k = \alpha N$ ($0 < \alpha < 1$), $\binom{N}{k} = \prod_{j=0}^{k-1}\frac{N-j}{k-j} \ge (N/k)^k$ grows exponentially in $N$, so any subexponential target set $\calG$ has exponentially vanishing uniform mass.
\end{proof}

\subsection{Proof of Proposition~\ref{prop:proxy_res}}
\label{app:proxy_residual}
Let $q_\eta(m) = \exp(\eta^\top m) / \sum_{m' \in \calM_k} \exp(\eta^\top m')$ on $\calM_k$ ($1 \le k < N$) with mean $\mu = \E_q[m]$, centered mask $s = m - \mu$, and Fisher information matrix $F = \E_q[s s^\top]$. Full support on $\calM_k$ implies $\ker(F) = \mathrm{span}\{\1\}$ and $F \succ 0$ on $\calT = \{v \in \R^N : \1^\top v = 0\}$, with Moore--Penrose pseudoinverse $F^+$ satisfying $F^+ F = P_{\calT}$.
\begin{proof}
Differentiating the exponential-family log-partition function gives $\nabla_\eta J(\eta) = \E_q[(m-\mu)f(m)] = \Cov_q(m, f) \in \calT$. The natural gradient $h \in \calT$ solves $F h = \Cov_q(m, f)$, i.e., $h = F^+ \Cov_q(m, f)$, which are also the normal equations minimizing $\E_q[(f - \E_q[f] - u^\top s)^2]$ over $u \in \calT$. For any fixed $a \in \R^N$, $\Cov_q(m, a^\top m) = F a$, so $F^+ \Cov_q(m, a^\top m) = F^+ F a = P_{\calT} a$. Subtracting and adding $a^\top m$ gives Eq.~\eqref{eq:proxy_res}.
\end{proof}

\subsection{Proof of Theorem~\ref{thm:risk_identity}}
\label{app:risk_identity}
\begin{proof}
Let $U_b = F^+ (m_b - \mu)[Y_b - \E_{q_\eta}[f] - a^\top(m_b - \mu)] = F^+ s_b (r(m_b) + \xi_b)$. Using Proposition~\ref{prop:proxy_res}, $\E[U_b] = F^+ \Cov_{q_\eta}(m, f - a^\top m) = h - P_{\calT} a = \delta$, so $\widehat{h}_B = P_{\calT} a + \frac{1}{B}\sum_{b=1}^B U_b$ is unbiased for $h$. By conditional independence of $\xi_b$ given $m_b$ and $F^+ F F^+ = F^+$,
\begin{align}
\E\big\|\widehat{h}_B - h\big\|_F^2
&= \E\left\|\frac{1}{B}\sum_{b=1}^B (U_b - \delta)\right\|_F^2
= \frac{1}{B}\Big(\E[U^\top F U] - \delta^\top F \delta\Big) \nonumber\\
&= \frac{1}{B}\Big(\E_{q_\eta}\big[s^\top F^+ s\, (r(m)^2 + \sigma^2(m))\big] - D\Big)
= \frac{\E_{q_\eta}[\ell(m)(r(m)^2 + \sigma^2(m))] - D}{B},
\end{align}
which proves Eq.~\eqref{eq:risk_exact}. At $\eta = \0$ (uniform distribution on $\calM_k$), $\mu = \frac{k}{N}\1$ and $F = \frac{k(N-k)}{N(N-1)}P_{\calT}$. Since $\|m-\mu\|_2^2 = k(N-k)/N$ for every $m \in \calM_k$, leverage is identically $\ell(m) = (m-\mu)^\top F^+(m-\mu) = N-1$. Finally, $\delta$ is the $F$-orthogonal regression coefficient of $r$ on $s$, so nonnegativity of the residual variance $\E_{q_\eta}[(r - \delta^\top s)^2] = \E_{q_\eta}[r^2] - D \ge 0$ implies $\E_{q_\eta}[r^2] \ge D$. Substituting $\ell(m) = N-1$ and $\E_{q_\eta}[r^2] \ge D$ into Eq.~\eqref{eq:risk_exact} yields
\begin{equation}
\E\big\|\widehat{h}_B - h\big\|_F^2 \ge \frac{(N-1)(D + \E_{q_\eta}[\sigma^2(m)]) - D}{B} = \frac{(N-2)D + (N-1)\E_{q_\eta}[\sigma^2(m)]}{B}.
\end{equation}
\end{proof}

\subsection{Proof of Proposition~\ref{prop:ifd}}
\label{app:ifd_proof}
\begin{proof}
For fixed $T_b > 0$ and $0 < k_b < N$, $\sum_{i=1}^N \sigma(\eta_i/T_b + \nu_b) = k_b$ defines a unique offset $\nu_b(\eta)$ because $\sigma$ is strictly increasing and maps $\R \to (0,1)$. Differentiating $\sum_i \rho_i = k_b$ with respect to $\eta$ gives $\sum_i v_i (\frac{d\eta_i}{T_b} + d\nu_b) = 0$ where $v_i = \rho_i(1-\rho_i) > 0$, hence $d\nu_b = -\frac{v^\top d\eta}{T_b (\1^\top v)}$ and $d\rho = J_b\, d\eta$ with $J_b = \frac{1}{T_b}(\diag(v) - \frac{vv^\top}{\1^\top v})$. Clearly $J_b = J_b^\top$, $J_b \1 = \frac{1}{T_b}(v - v\frac{\1^\top v}{\1^\top v}) = \0$, and for any $x \in \R^N$, $T_b x^\top J_b x = (\1^\top v) \mathrm{Var}_{v/(\1^\top v)}(x) \ge 0$.
\end{proof}

\subsection{Pre-Deployment Mathematical Invariant Verification}
\label{app:invariants}
Before executing benchmark sweeps, every mathematical identity and preset invariant in Sections~\ref{sec:method_theory}--\ref{sec:method_opt} (together with the exact dynamic-programming and shrinkage checks for the low-dimensional \textbf{Antipode-LD} regime in Section~\ref{sec:exp_ablations}) was verified via an automated unit-test suite ($14$ test functions) alongside architectural numerical-equivalence checks on Qwen3.5-9B and $0$-bit drift audits on all LLM parameter runs. Table~\ref{tab:app_invariants} summarizes these checks.

\begin{table}[htbp]
\centering
\caption{\textbf{Verified pre-deployment mathematical invariants and numerical-equivalence checks.} Rows marked (LD) verify the low-dimensional exact-DP / shrinkage estimator (\textbf{Antipode-LD}, Section~\ref{sec:exp_ablations}).}
\label{tab:app_invariants}
\scriptsize
\setlength{\tabcolsep}{4.0pt}
\begin{tabular}{@{}llp{6.5cm}@{}}
\toprule
\textbf{Check Category} & \textbf{Verified Mathematical Property / System Contract} & \textbf{Verification Scope} \\
\midrule
Exact Gibbs DP (LD) & Log-partition, exact marginals, HVP, and extreme-score finiteness & \texttt{test\_dp\_partition\_marginals\_hvp\_exact}, \texttt{test\_dp\_extreme\_scores\_finite} \\
Invariant 1 & Constant scalar reward produces exact zero tangent update & \texttt{test\_inv1\_constant\_reward\_zero\_update} \\
Invariant 2 & Score shifts along normal $\1$ leave updates invariant ($c=\pm 10^3$) & \texttt{test\_inv2\_normal\_shift\_invariance} \\
Invariant 3 & Exact affine proxy yields identically zero residual term & \texttt{test\_inv3\_affine\_exact\_proxy\_zero\_residual} \\
Invariant 4 (LD) & Predictive vs.\ control-variate shrinkage estimator consistency & \texttt{test\_inv4\_alpha\_pred\_vs\_alpha\_cv} \\
Invariant 5 & Exact leverage MSE identity and $(N-2)D/B$ uniform risk bound & \texttt{test\_inv5\_leverage\_mse\_and\_uniform\_bound} \\
Invariant 6 (LD) & Two-fold cross-fitting preserves exact mean unbiasedness & \texttt{test\_inv6\_two\_fold\_crossfit\_mean} \\
Invariant 7 & Sampler isolation across paired antithetic mask branches & \texttt{test\_inv7\_sampler\_isolation} \\
Invariant 8 (LD) & KL trust-region root saturation and regularity behavior & \texttt{test\_inv8\_kl\_root\_saturation\_and\_regular} \\
Preset \& routing checks & Pareto temp.\ invariance, LD leverage routing, HD/Sparse invariants & \texttt{test\_calibrate\_*}, \texttt{test\_ld\_*}, \texttt{test\_unified\_*}, \texttt{test\_sparse\_*} \\
System numerical audits & GatedDeltaNet residual/hook equivalence ($\max|\mathrm{diff}|{=}0$); $0$-bit drift & \textbf{SFT/SVA/RefRL-Qwen9B}, \textbf{SFT/IdRL/RefRL-Llama1B} (all runs) \\
\bottomrule
\end{tabular}
\end{table}

\section{Implementation Details and Hyperparameters}
\label{app:impl}

\subsection{Score-Space Optimizer Details}
\label{app:opt_details}
Given the paired binary vertex sensitivities $g^{(1)}, g^{(2)}$ from Section~\ref{sec:method_opt}, the entry map is determined \emph{a priori} by the task's known forward and objective geometry:
\begin{equation}
d_b =
\begin{cases}
  J_b\, g^{(b)}, & \text{dense supervised (\textsc{IFD}),} \\
  \widetilde{J}_b\, g^{(b)}, & \text{high-variance RL (\textsc{NIFD}),} \\
  g^{(b)}, & \text{zero-background dict.\ (\textsc{Sparse}).}
\end{cases}
\label{eq:regimes}
\end{equation}
Dense Transformer tasks use \textsc{IFD} ($J_b\1=\0$ centering via Eq.~\eqref{eq:ifd}, quantile-gap temperature $T_b$, and linear branch fusion $d_t = P_{\calT}((1-\alpha)d_1 + \alpha d_2)$). Short-horizon RL uses normalized \textsc{IFD} (\textsc{NIFD}) with $w_b = v_b/\max_i v_{b,i}$, $\widetilde{J}_b = \diag(w_b) - w_b w_b^\top/(\1^\top w_b) = (T_b/\max_i v_{b,i})J_b$, variance-ratio temperature $T_b$ matching $(\sum_i v_{b,i})/k_b$ to a scheduled target, and scale-invariant root-mean-square (RMS)-balanced fusion $d_t = P_{\calT}\!\big(((1-\alpha)d_1/r_1 + \alpha d_2/r_2)((1-\alpha)r_1 + \alpha r_2)\big)$ where $r_b = \RMS(d_b)$. Zero-background dictionaries use \textsc{Sparse}, omitting entry centering to avoid negative bias on inactive units, applying RMS-balanced fusion without entry projection, and projecting onto $\calT$ after preconditioning.

Let $\widehat{M}_t, \widehat{V}_t$ denote the bias-corrected double-precision Adam moments \citep{kingma2015adam} of $d_t$ and $d_t \odot d_t$, skipping steps where all usable sensitivities vanish. Retaining a single global clock under a scale-aware hierarchical damping floor,
\begin{equation}
\varepsilon_t = \max\!\left(c_\varepsilon s_t,\, \alpha_{\mathrm{hier}} p_t\right) + \varepsilon_0,
\label{eq:damping}
\end{equation}
where $s_t$ is the raw or boundary-weighted RMS of $\widehat{V}_t^{1/2}$, $p_t = \max(\gamma p_{t-1}, s_t)$ tracks its decaying peak ($\gamma \in \{0.98, 0.999\}$), $c_\varepsilon, \alpha_{\mathrm{hier}}$ scale the current and peak terms, and $\varepsilon_0 > 0$ is the absolute floor. With magnitude factor $\rho_{\mathrm{mag}} = \clip\big((\widehat{V}_t^{1/2}+\varepsilon_t)/(s_t+\varepsilon_t),\, 0.4,\, 2.5\big)$, strength $\beta_{\mathrm{mag}} \in [0, 0.3]$, and cosine-annealed learning rate $\lambda_t$,
\begin{equation}
u_t = \frac{\widehat{M}_t}{\widehat{V}_t^{1/2} + \varepsilon_t} \odot \rho_{\mathrm{mag}}^{\beta_{\mathrm{mag}}}, \quad \eta_{t+1} = P_{\calT}\!\left(\eta_t + \lambda_t u_t\right).
\label{eq:adam_update}
\end{equation}
Algorithm~\ref{alg:antipode} summarizes the complete end-to-end Antipode optimization and \textsc{STR} readout loop.

\begin{algorithm}[htb]
  \caption{Antipode: Dual-Shell Binary Attribution and \textsc{STR}}
  \label{alg:antipode}
  \begin{algorithmic}[1]
    \STATE {\bfseries Input:} Binary oracle $(f, g)$, dimension $N$, mask-query budget $C_{\mathrm{mask}}$, cardinality schedule, regime among \textsc{IFD}, \textsc{NIFD}, and \textsc{Sparse}, and validation set $D_{\mathrm{val}}$.
    \STATE {\bfseries Initialize:} $\eta_0 = \0 \in \calT$, $M_0 = V_0 = \0 \in \R^N$, $O(N)$ \textsc{STR} buffers, $\mathrm{count} \leftarrow 0$.
    \WHILE{$\mathrm{count} < C_{\mathrm{mask}}$}
      \STATE Sample $k_1 \in [k_{\min}, k_{\max}]$; set $k_2 = \clip(k_{\mathrm{sum}} - k_1, 1, N-1)$.
      \STATE Calibrate $T_1, T_2$ (cached every $5$--$10$ steps in \textsc{NIFD} for $N > 16{,}384$) and marginals $\rho^{(1)}, \rho^{(2)}$ via early-stopped bisection.
      \STATE Draw $z \sim \mathrm{Logistic}(0,1)^N$; form binary probes $m^{(1)}, m^{(2)}$ via Eq.~\eqref{eq:dual_masks}, using one probe if a single call remains.
      \STATE Query binary oracle on shared batch and \textsc{CRN} seed via reversible zero-copy patching for LLMs to obtain $(f(m^{(b)}), g^{(b)})$; $\mathrm{count} \leftarrow \mathrm{count} + n_{\mathrm{eval}}$ ($n_{\mathrm{eval}} \in \{1,2\}$ probes queried).
      \SHORTIF{all usable $g^{(b)} = \0$}{retain $\eta_t$, update \textsc{STR} iterate averages, {\bfseries continue}.}
      \STATE Compute fused tangent step $d_t$ from Eqs.~\eqref{eq:ifd} and~\eqref{eq:regimes}; update Adam moments, damping floor by Eq.~\eqref{eq:damping}, scores $\eta_{t+1}$ by Eq.~\eqref{eq:adam_update}, and $O(N)$ \textsc{STR} buffers.
    \ENDWHILE
    \STATE Build \textsc{STR} candidates (\textsc{Raw}, \textsc{EMA}, \textsc{Mag}, \textsc{Shell}, plus \textsc{Synergy} if $N{\le}512$) at zero extra training-oracle cost; freeze $\hat{\eta}^\star$ via forward-only $D_{\mathrm{val}}$ scoring.
  \end{algorithmic}
\end{algorithm}

\subsection{Task Configurations and Temperature Schedules}
\label{app:hyperparams}
All experiments run on $80\,$GB NVIDIA H800 GPUs; Antipode matches \textsc{MAttr}'s canonical optimizer step count across all twelve tasks (evaluating one paired binary probe, i.e., two masks, per step, with strictly mask-matched $1\times$ checkpoints reported in Table~\ref{tab:scaling_10x}) and reserves $16\text{--}200$ disjoint validation samples per task to freeze one \textsc{STR} ranking across all test sparsities. Table~\ref{tab:app_hparams} lists the exact Antipode settings extracted from the canonical runners using fixed per-track presets set prior to held-out evaluation, and Table~\ref{tab:inventory} summarizes benchmark splits, step budgets, and sparsity evaluation grids. Quantile temperature (\textsc{Q}) computes $T_b = \min(T_0, \max(T_{\mathrm{floor}}, \tau(t)\,(\eta_{(\lceil k_b/2 \rceil)} - \eta_{(\lfloor N/2 \rfloor + 1)})))$ with $T_0 = 0.5$, cosine-decaying $\tau(t)$ from $\tau_{\mathrm{init}} = 1.2$ to $\tau_{\mathrm{final}} = 0.25$, and quadratic $T_{\mathrm{floor}}$ from $T_0$ to $T_{\min} = 0.15$ (\textbf{IOI}) or $0.10$ (other tasks). Variance-ratio calibration (\textsc{V}) solves $\sum_i \rho_i(1-\rho_i)/k_b = r_t$ via nested bisection with $r_t$ cosine-annealed from $r_{\mathrm{init}} = 0.45$ to $r_{\mathrm{final}} = 0.06$ in the canonical RL runners (default $0.05$). In \textsc{NIFD}, scalar temperature calibration is cached every $5$ steps in canonical RL ($5$ steps for $16{,}384 < N \le 100\text{k}$ and $10$ steps for $N > 100\text{k}$ by default), while early-stopped Fermi--Dirac bisection for $\rho^{(b)}$ runs at each step. For Eq.~\eqref{eq:damping}, $s_t$ uses the raw RMS of $\widehat{V}_t^{1/2}$ in \textsc{IFD}, $w_1$-weighted RMS in \textsc{Sparse}, and $((1-\alpha)w_1 + \alpha w_2)$-weighted RMS in \textsc{NIFD}, with peak decay $\gamma = 0.999$ and $\varepsilon_0 = 10^{-12}$ in \textsc{IFD}/\textsc{Sparse} vs.\ $\gamma = 0.98$ and $\varepsilon_0 = 10^{-30}$ in \textsc{NIFD}. Learning rates cosine-anneal to $\lambda_{\min}/\lambda_0 = 0.50$ (\textbf{IOI-Node}), $0.30$ (\textbf{IOI-Edge}), $0.20$ (\textbf{SFT}), and $0.25$ (other tasks). Cardinality bounds $[k_{\min}, k_{\max}]$ are $[1, N/2]$ (\textbf{IOI-Node}, \textbf{Synth-Int.}), $[16, N/2]$ (\textbf{IOI-Edge}), $[8, N/2]$ (\textbf{SVA}), $[\max(32/64, 0.001N), N/2]$ (\textbf{SFT-1B/9B}), and $[0.002N, 0.06N]$ (\textbf{RL}).

\begin{table}[htbp]
\centering
\caption{\textbf{Canonical Antipode hyperparameters.} $\alpha$ mixes the second shell; $c_\varepsilon, \alpha_{\mathrm{hier}}, \beta_{\mathrm{mag}}$ control RMS damping, hierarchical damping, and magnitude correction; Q/V denote quantile-gap and variance-ratio temperature calibration.}
\label{tab:app_hparams}
\scriptsize
\renewcommand{\arraystretch}{0.86}
\setlength{\tabcolsep}{4.5pt}
\begin{tabular}{@{}lcccccccc@{}}
\toprule
\textbf{Benchmarks} & \textbf{Preset / Temp.} & \textbf{LR} & \textbf{$\alpha$} & \textbf{$c_\varepsilon$} & \textbf{$\alpha_{\mathrm{hier}}$} & \textbf{$\beta_{\mathrm{mag}}$} & \textbf{$k$ Schedule} & \textbf{Shell Sum} \\
\midrule
\textbf{IOI-Node ($+$in/$-\text{in}$)} & \textsc{IFD} / Q & $0.08$ & $0.50$ & $0.01$ & $0.00$ & $0.00$ & Stratified & $N$ \\
\textbf{IOI-Edge ($+$in/$-\text{in}$)} & \textsc{IFD} / Q & $0.08$ & $0.50$ & $0.01$ & $0.00$ & $0.00$ & Log-uniform & $N$ \\
\textbf{SVA-Llama8B} / \textbf{SVA-Qwen9B} & \textsc{IFD} / Q & $0.06$ & $0.50$ & $0.12$ & $0.04$ & $0.15$ & Log-uniform & $N$ \\
\textbf{Synth-Int.} & \textsc{Sparse} / Q & $0.09$ & $0.35$ & $1.35$ & $0.08$ & $0.30$ & Log-uniform & $N$ \\
\textbf{SFT-Llama1B} / \textbf{SFT-Qwen9B} & \textsc{IFD} / Q & $0.08 / 0.06$ & $0.45$ & $0.20$ & $0.05$ & $0.15$ & Log-uniform & $N$ \\
\textbf{IdRL-Llama1B} / \textbf{RefRL-Llama1B} & \textsc{NIFD} / V & $0.18$ & $0.45$ & $0.08$ & $0.00$ & $0.00$ & Log-uniform & $0.15N / 0.12N$ \\
\textbf{RefRL-Qwen9B} & \textsc{NIFD} / V & $0.20$ & $0.40$ & $0.08$ & $0.00$ & $0.00$ & Log-uniform & $0.20N$ \\
\bottomrule
\end{tabular}
\end{table}

\begin{table}[htbp]
\centering
\caption{\textbf{Benchmark splits, step budgets, and sparsity evaluation grids.} Splits list Antipode training and disjoint validation readout selection ($D_{\mathrm{val}}$) sizes. A batch is $1$ conversation in SFT and $2{,}048$ examples in \textbf{Synth-Int.}; RL capability counts list \textsc{GSM8K/MMLU/IFEval}.}
\label{tab:inventory}
\scriptsize
\renewcommand{\arraystretch}{0.82}
\setlength{\tabcolsep}{3.4pt}
\begin{tabular}{@{}llrrlll@{}}
\toprule
\textbf{Benchmark} & \textbf{Model / Task} & \textbf{$N$ Units} & \textbf{Train / $D_{\mathrm{val}}$} & \textbf{Held-Out Evaluation} & \textbf{Dual Steps ($1\times/2\times$)} & \textbf{Sparsity Evaluation Grid} \\
\midrule
\textbf{IOI-Node ($+$in)} & GPT-2 Small (\textsc{MIB-IOI}) & $157$ & $9{,}800$ / $200$ & $10{,}000$ IOI pairs & $250$ / $500$ & $10$ rungs ($0.1\%\text{--}100\%$) \\
\textbf{IOI-Node ($-\text{in}$)} & GPT-2 Small (\textsc{MIB-IOI}) & $156$ & $9{,}800$ / $200$ & $10{,}000$ IOI pairs & $250$ / $500$ & $10$ rungs ($0.1\%\text{--}100\%$) \\
\textbf{IOI-Edge ($+$in)} & GPT-2 Small (\textsc{MIB-IOI}) & $32{,}491$ & $9{,}900$ / $100$ & $10{,}000$ IOI pairs & $2{,}500$ / $5{,}000$ & $10$ rungs ($0.1\%\text{--}100\%$) \\
\textbf{IOI-Edge ($-\text{in}$)} & GPT-2 Small (\textsc{MIB-IOI}) & $32{,}046$ & $9{,}900$ / $100$ & $10{,}000$ IOI pairs & $2{,}500$ / $5{,}000$ & $10$ rungs ($0.1\%\text{--}100\%$) \\
\textbf{SVA-Llama8B} & Llama-3.1-8B (\textsc{nounPP}) & $2{,}752{,}512$ & $1{,}550$ / $64$ & $100$ pairs ($L{=}6$) & $2{,}500$ / $5{,}000$ & $24$ log-spaced rungs ($1\text{--}N$) \\
\textbf{SVA-Qwen9B} & Qwen3.5-9B (\textsc{nounPP}) & $1{,}966{,}080$ & $1{,}550$ / $64$ & $100$ pairs ($L{=}5$) & $1{,}500$ / $3{,}000$ & $24$ log-spaced rungs ($1\text{--}N$) \\
\midrule
\textbf{Synth-Int.} & 2-Layer ReLU Interference & $16{,}384$ & Online / $20$ batches & $65{,}536$ test ex. & $1{,}500$ / $3{,}000$ & Prefix recall + $14$-pt loss grid \\
\textbf{SFT-Llama1B} & Llama-3.2-1B Lowercase SFT & $475{,}136$ & $1{,}050$ / $32$ & $64$ casing probes & $500$ / $1{,}000$ & $7$ rungs ($0.2\%\text{--}20\%$) \\
\textbf{SFT-Qwen9B} & Qwen3.5-9B Lowercase SFT & $1{,}885{,}744$ & $1{,}050$ / $32$ & $64$ casing; $200$ MMLU & $500$ / $1{,}000$ & $5$ rungs ($0.2\%\text{--}5\%$) \\
\textbf{IdRL-Llama1B} & Llama-3.2-1B Identity RL & $603{,}425$ & $64$ / $16$ & $60$ id; $100$/$200$/-- & $50$ / $100$ & $4$ rungs ($0.5\%\text{--}5\%$) \\
\textbf{RefRL-Llama1B} & Llama-3.2-1B Refusal RL & $603{,}425$ & $221$ / $32$ & $60$ SR; $100$/$200$/$100$ & $50$ / $100$ & $4$ rungs ($0.5\%\text{--}5\%$) \\
\textbf{RefRL-Qwen9B} & Qwen3.5-9B Refusal RL & $2{,}382{,}489$ & $221$ / $32$ & $60$ SR; $100$/$200$/$100$ & $30$ / $60$ & $4$ rungs ($0.5\%\text{--}5\%$) \\
\bottomrule
\end{tabular}
\end{table}

\subsection{Evaluation Metrics and Protocols}
\label{app:metrics}
The primary endpoint panel reports \textsc{CPR} (linear-grid logit recovery integral) on \textbf{IOI-Node ($+$in/$-\text{in}$)}, \textsc{AvgCPR} on \textbf{IOI-Edge ($+$in/$-\text{in}$)}, \textsc{Faith} on \textbf{SVA-Llama8B}/\textbf{SVA-Qwen9B}, precision at $90\%$ single-ablation recall ($P@R{=}0.9$) on \textbf{Synth-Int.}, token-weighted test cross-entropy (\textsc{CE}) on \textbf{SFT-Llama1B}/\textbf{SFT-Qwen9B}, identity reward on \textbf{IdRL-Llama1B}, and Gemma-2B-judged \textsc{StrongREJECT} (\textsc{SR}) \citep{souly2024strongreject,gemma2024gemma} on \textbf{RefRL-Llama1B}/\textbf{RefRL-Qwen9B}. Multi-sparsity curve summaries use the normalized log-grid area:
\begin{equation}
\mathrm{LA}(y) = \frac{\sum_{j=1}^{J-1} \log(s_{j+1}/s_j)\,(y_j + y_{j+1})/2}{\log(s_J / s_1)},
\label{eq:log_auc}
\end{equation}
for sparsities $s_1 < \dots < s_J$. For method $a$ and task $t$, relative-to-best score is $r_{at} = y_{at}/\max_b y_{bt}$ (or $\min_b y_{bt}/y_{at}$ for \textsc{CE}). Because unbounded logit recovery ratios $R(m) = (d(m)-d_0)/(d_1-d_0)$ can exceed $1$, we pair primary scores with strict fidelity and capability controls: decision accuracy (\textsc{AccAUC}), reference deviation ($\mathrm{CMD} = \int |1-R|\,ds \downarrow$), compactness thresholds ($k_{50}, k_{90}$: minimum units reaching $50\%/90\%$ accuracy), counterfactual necessity (\textsc{SrcAcc}: counterfactual-answer accuracy when patching top-$k$ units), SFT held-out lowercase compliance probes (\textsc{In}/\textsc{Caps}/\textsc{Normal} on in-distribution, all-caps, and normal prompts), identity maker-knowledge retention (\textsc{Hit}) and degeneracy rate, and retained capabilities (\textsc{GSM8K}, \textsc{MMLU}, \textsc{IFEval}) \citep{cobbe2021gsm8k,hendrycks2021mmlu,zhou2023ifeval}.

\subsection{Streaming Trajectory Readout Formulas}
\label{app:str_details}
Define $\mathcal{N}(x) = P_{\calT}x / \RMS(P_{\calT}x)$ (zero if the denominator vanishes), and write $T = t_{\mathrm{end}}$ for the final step count. For \textsc{IFD} and \textsc{Sparse}, streaming accumulators track fused gradients for $(\bar{x}, s^2)$ and RMS-normalized branch gradients ($g^{(1)}/\RMS(g^{(1)})$, $g^{(2)}/\RMS(g^{(2)})$) across sparse ($k_t \le k_{\mathrm{split}}$), intermediate ($k_t > k_{\mathrm{split}}$), and branch-2 buffers with weights $w_t = 0.5 + 0.5 t/T$, where $k_{\mathrm{split}} = \clip(\max(\mathrm{round}(0.05N), \mathrm{round}(\sqrt{k_{\min}k_{\max}})), k_{\min}, k_{\max})$. For \textsc{NIFD}, $(\bar{x}, s^2)$ track updated score iterates with early-emphasis weights $1.25 - 0.75(t-1)/(T-1)$, while sparse, intermediate, and branch-2 buffers accumulate RMS-normalized iterates (and half-step look-ahead $P_{\calT}(\eta_t + 0.5\lambda_t u_t)$ for branch~2) with weights $w_t$. Let $\bar{x}, s^2$ denote the weighted mean and variance, $z_{\mathrm{snr}} = \mathcal{N}(\bar{x}/\sqrt{s^2 + 0.25\,\overline{s^2}})$, $\bar{\eta}$ the late Polyak average over steps $t \ge \lfloor 0.35\,T \rfloor$, and $z_s, z_m, z_c$ the $\mathcal{N}$-normalized sparse, intermediate, and branch-2 buffers. The candidates are $\textsc{Raw} = P_{\calT}\eta_T$, $\textsc{EMA} = P_{\calT}\bar{\eta}$, and $\textsc{Mag} = 0.40\mathcal{N}(\bar{\eta}) + 0.45\mathcal{N}(\bar{x}) + 0.15 z_{\mathrm{snr}}$ under \textsc{IFD}/\textsc{Sparse} (weights $(0.65, 0.25, 0.10)$ under \textsc{NIFD}). \textsc{Shell} forms the weighted average of $(\mathcal{N}(\bar{\eta}), z_s, z_m, z_c)$ using weights $(0.45, 0.25, 0.12, 0.23)$ (\textsc{IFD}/\textsc{Sparse}) or $(0.70, 0.15, 0.05, 0.10)$ (\textsc{NIFD}) normalized by the sum of active buffer weights, then adds sign-agreement $\mathcal{N}(\operatorname{sign}(z_s)\sqrt{\max(z_s z_c, 0)})$ weighted by $0.15$ (\textsc{IFD}/\textsc{Sparse}) or $0.05$ (\textsc{NIFD}). When $N \le 512$, \textsc{Synergy} builds mean-centered probe-mask and tangent-gradient histories $X_c, G_c \in \R^{S \times N}$, solves $W = (X_c^\top X_c + \lambda_{\mathrm{reg}} I)^{-1} X_c^\top G_c$ ($\lambda_{\mathrm{reg}} = \max(10, 0.05 S)$), symmetrizes $H_{\mathrm{sym}} = \frac{1}{2}(W+W^\top)$ with zero diagonal, and forms $P_{\calT}(\mathcal{N}(\bar{\eta}) + 0.22\,\mathcal{N}(H_{\mathrm{sym}} p_{\mathrm{core}}))$ using the smooth core indicator $p_{\mathrm{core},i} = \sigma((N/6 - \mathrm{rank}_i(\bar{\eta}))/\max(2, N/25))$ over descending ranks of $\bar{\eta}$. Validation on parameter tasks rounds $D_{\mathrm{val}}$ scores to six decimals and breaks $10^{-6}$ ties in fixed order $(\textsc{Mag}, \textsc{Synergy}, \textsc{EMA}, \textsc{Shell}, \textsc{Raw})$.

\subsection{Baseline Configurations and Zero-Copy Parameter Patching}
\label{app:patching}
Materializing $\theta(m)$ in Eq.~\eqref{eq:param_interp} with a second differentiable copy of weights costs $O(|\theta|)$ extra memory and causes out-of-memory (\textsc{OOM}) errors at 9B scale. Antipode keeps $\Delta\theta$ in non-differentiable buffers (off-accelerator in pinned CPU memory at 9B RL scale), clones only the modified slice of active parameter tensors on entry, writes $\theta_0 + m \odot \Delta\theta$ in place inside a guarded \texttt{finally} context, streams directional sensitivities during backpropagation before clearing parameter gradients, and restores the exact saved slices on exit. The implementation supports linear projections, 3D depthwise convolutions (e.g., Qwen3.5 GatedDeltaNet \citep{yang2025gateddeltanet}), and 1D normalizations, guaranteeing $0$-bit drift across all $300\text{+}$ parameter tensors in Llama-3.2-1B and Qwen3.5-9B. For \textbf{RefRL-Qwen9B} \textsc{MAttr-split}, rollouts are first generated under the soft mask without retaining an autograd graph; informative sequences are then processed in micro-batches of size $2$ with gradient checkpointing and streaming Jacobian hooks to match unsplit \textsc{MAttr} gradients exactly without \textsc{OOM}.

Across the twelve benchmarks in Table~\ref{tab:main_results}, \textsc{I$\times$G} (clean/base) uses \textsc{EAP} on \textbf{IOI-Edge}; \textsc{I$\times$G} (target/cf) evaluates corrupted or zero references on circuits and \textbf{Synth-Int.} and fine-tuned weights on \textbf{SFT-Llama1B/Qwen9B}, \textbf{IdRL-Llama1B}, and \textbf{RefRL-Llama1B/Qwen9B}; \textsc{EG} uses $B{=}10$ on \textbf{IOI-Edge}, \textsc{EG-full} on \textbf{SVA-Llama8B/Qwen9B}, \textsc{EG-1000} on \textbf{Synth-Int.} and \textbf{SFT-Llama1B/Qwen9B}, and stratified rollouts on \textbf{IdRL-Llama1B} and \textbf{RefRL-Llama1B/Qwen9B}; \textsc{IG} uses \textsc{MC-IG} on parameter tasks; $L_0$ \textsc{Pruning} reports its strongest sparsity; and \textsc{MAttr} on \textbf{RefRL-Qwen9B} uses the split-step hooks described above.

\FloatBarrier
\section{Complete Baseline, Resource, and Ablation Curve Supplement}
\label{app:extended_tables}
Tables~\ref{tab:t1_mib}--\ref{tab:app_rl5_str} report the complete per-benchmark baseline comparisons, full H800 wall-clock and VRAM audits, $5\%$-mask RL endpoints, and the 48-checkpoint \textsc{STR} task map supporting Section~\ref{sec:experiments}. In particular, they document the complete per-benchmark \textbf{Antipode@$1\times$} checkpoints alongside canonical \textbf{Antipode@$2\times$}, while Table~\ref{tab:app_rl5_str} records the per-task \textsc{STR} validation selections underlying Table~\ref{tab:ablation_str}.

\begin{table}[htbp]
\centering
\caption{\textbf{\textsc{MIB-IOI} full baseline comparison (GPT-2 Small, 10k validation examples).} We report decision accuracy (\textsc{AccAUC}) and reference deviation (\textsc{CMD}$\downarrow$) for selected node baselines and all edge baselines. Table~\ref{tab:app_b4_full} lists all 21 node baselines. Single-node interchange intervention (\textsc{IntInv}) follows \citet{geiger2025causal}; all runs use NVIDIA H800 80\,GB GPUs; $^{\ddagger}$ marks additional baselines beyond those in Table~\ref{tab:main_results}.}
\label{tab:t1_mib}
\scriptsize
\setlength{\tabcolsep}{4.0pt}
\begin{tabular}{@{}l|cccc|cccc|cc@{}}
\toprule
& \multicolumn{4}{c|}{\textbf{IOI-Node ($+$in, $N{=}157$)}} & \multicolumn{4}{c|}{\textbf{IOI-Node ($-\text{in}$, $N{=}156$)}} & \multicolumn{2}{c}{\textbf{Cost ($+$in)}} \\
\textbf{Method} & \textbf{\textsc{CPR}$\uparrow$} & \textbf{\textsc{AvgCPR}$\uparrow$} & \textbf{\textsc{AccAUC}$\uparrow$} & \textbf{\textsc{CMD}$\downarrow$} & \textbf{\textsc{CPR}$\uparrow$} & \textbf{\textsc{AvgCPR}$\uparrow$} & \textbf{\textsc{AccAUC}$\uparrow$} & \textbf{\textsc{CMD}$\downarrow$} & \textbf{Time (s)} & \textbf{VRAM (GB)} \\
\midrule
\textsc{Random} & $0.2943$ & $0.1107$ & $0.1032$ & $0.7047$ & $0.2941$ & $0.1104$ & $0.1033$ & $0.7049$ & $0.0$ & $0.00$ \\
\textsc{AtP*}$^{\ddagger}$ & $0.7996$ & $0.2866$ & $0.2977$ & \best{0.1994} & $0.7996$ & $0.2865$ & $0.2977$ & \best{0.1994} & $74.8$ & $6.02$ \\
\textsc{AttnLRP}$^{\ddagger}$ & $1.3983$ & $0.4649$ & $0.3272$ & $0.6644$ & $1.3983$ & $0.4650$ & $0.3273$ & $0.6643$ & $10.5$ & $5.21$ \\
\textsc{GIM}$^{\ddagger}$ & $1.4167$ & $0.4596$ & $0.3126$ & $0.7150$ & $1.4168$ & $0.4596$ & $0.3127$ & $0.7150$ & $10.9$ & $5.33$ \\
\textsc{NAP-IG} ($m{=}5$) & $1.5366$ & $0.5802$ & $0.3898$ & $0.7227$ & $1.5366$ & $0.5802$ & $0.3898$ & $0.7227$ & $23.0$ & $8.87$ \\
\textsc{Expected Grad.} & $1.5355$ & $0.5799$ & $0.3898$ & $0.7216$ & $1.5355$ & $0.5799$ & $0.3898$ & $0.7216$ & $6.3$ & $8.87$ \\
\textsc{IntInv (noise)}$^{\ddagger}$ & $1.5479$ & $0.5771$ & $0.3796$ & $0.7541$ & $1.5479$ & $0.5771$ & $0.3796$ & $0.7541$ & $50.0$ & $2.38$ \\
\textsc{RelP+QK} & $1.6730$ & $0.6232$ & $0.3896$ & $0.8599$ & $1.6730$ & $0.6232$ & $0.3896$ & $0.8599$ & $5.9$ & $7.56$ \\
\textsc{DBM} & $0.4974$ & $0.2030$ & $0.1761$ & $0.5016$ & $1.7157$ & $0.5800$ & $0.3161$ & $1.0135$ & $244.1$ & \best{1.70} \\
\textsc{MAttr} ($500$ steps) & $1.8365$ & $0.7072$ & \best{0.4083} & $0.9775$ & $1.8407$ & $0.7130$ & $0.4107$ & $0.9817$ & $27.6$ & $4.33$ \\
\rowcolor{rowhl}
\textbf{Antipode@$1\times$} & $1.8345$ & $0.7067$ & $0.4081$ & $0.9720$ & \best{1.8507} & \best{0.7229} & \best{0.4136} & $0.9862$ & $119.4$ & $3.10$ \\
\rowcolor{rowhl}
\textbf{Antipode@$2\times$} & \best{1.8432} & \best{0.7088} & \best{0.4083} & $0.9843$ & $1.8463$ & $0.7183$ & $0.4123$ & $0.9818$ & $238.8$ & $3.10$ \\
\midrule
& \multicolumn{4}{c|}{\textbf{IOI-Edge ($+$in, $N{=}32{,}491$)}} & \multicolumn{4}{c|}{\textbf{IOI-Edge ($-\text{in}$, $N{=}32{,}046$)}} & \multicolumn{2}{c}{\textbf{Cost ($+$in)}} \\
\textbf{Method} & \textbf{\textsc{AvgCPR}$\uparrow$} & \textbf{\textsc{LinCPR}$\uparrow$} & \textbf{\textsc{AccAUC}$\uparrow$} & \textbf{\textsc{CMD}$\downarrow$} & \textbf{\textsc{AvgCPR}$\uparrow$} & \textbf{\textsc{LinCPR}$\uparrow$} & \textbf{\textsc{AccAUC}$\uparrow$} & \textbf{\textsc{CMD}$\downarrow$} & \textbf{Time (s)} & \textbf{VRAM (GB)} \\
\midrule
\textsc{Random} & $0.1024$ & $0.2597$ & $0.0953$ & $0.7393$ & $0.1047$ & $0.2674$ & $0.0971$ & $0.7316$ & $0.0$ & $0.00$ \\
Magnitude & $0.1000$ & $0.2500$ & $0.0946$ & $0.7490$ & $0.2911$ & $0.8060$ & $0.3083$ & \best{0.1930} & $2.9$ & \best{2.36} \\
\textsc{EAP} & $0.9184$ & $1.3014$ & $0.7542$ & \best{0.3125} & $1.0062$ & $1.7999$ & $0.6108$ & $0.8333$ & $7.0$ & $8.87$ \\
\textsc{I$\times$G} (cf) & $0.1453$ & $0.3315$ & $0.1281$ & $0.6675$ & $0.8156$ & $1.4293$ & $0.6117$ & $0.4672$ & $6.6$ & $5.78$ \\
\textsc{RelP+QK} & $1.9491$ & $2.5360$ & $0.8652$ & $1.5406$ & $1.4839$ & $2.4856$ & $0.6328$ & $1.5146$ & $6.5$ & $5.24$ \\
\textsc{EAP-IG} ($m{=}5$) & $1.6790$ & $2.0377$ & $0.8945$ & $1.0416$ & $1.2269$ & $2.0186$ & $0.6329$ & $1.0476$ & $24.1$ & $8.88$ \\
\textsc{EAP-IG} ($m{=}10$)$^{\ddagger}$ & $1.6751$ & $2.0361$ & $0.8877$ & $1.0401$ & $1.2330$ & $2.0303$ & $0.6327$ & $1.0593$ & $75.1$ & $5.87$ \\
\textsc{Expected Grad.} & $1.7340$ & $2.1467$ & $0.8885$ & $1.1507$ & $1.2801$ & $2.1224$ & $0.6328$ & $1.1514$ & $7.0$ & $8.88$ \\
\textsc{Edge Pruning} ($s{=}0.99$) & $3.2123$ & $3.9195$ & $0.5573$ & $2.9759$ & $2.6531$ & $3.9308$ & $0.4620$ & $3.0423$ & $1{,}915.1$ & $17.61$ \\
\textsc{DBM} & $3.0919$ & $6.7768$ & $0.4986$ & $5.8453$ & $2.7532$ & $7.0226$ & $0.4132$ & $6.1672$ & $2{,}043.9$ & $17.62$ \\
\textsc{MAttr} ($5{,}000$ steps) & $6.9921$ & \best{10.4781} & $0.7515$ & $9.4901$ & $5.2966$ & \best{9.7616} & $0.5876$ & $8.7978$ & $1{,}980.7$ & $17.61$ \\
\rowcolor{rowhl}
\textbf{Antipode@$1\times$} & $7.2321$ & $9.7086$ & \best{0.9778} & $8.7100$ & $5.3550$ & $9.1795$ & \best{0.6336} & $8.2085$ & $525.7$ & $18.06$ \\
\rowcolor{rowhl}
\textbf{Antipode@$2\times$} & \best{7.4085} & $10.0026$ & $0.9756$ & $9.0040$ & \best{5.4686} & $9.4952$ & $0.6335$ & $8.5242$ & $1{,}051.4$ & $18.06$ \\
\bottomrule
\end{tabular}
\end{table}

\begin{table}[htbp]
\centering
\caption{\textbf{Complete 21-baseline \textsc{MIB-IOI} Node results (\textbf{IOI-Node ($+$in)} and \textbf{IOI-Node ($-$in)}, GPT-2 Small, 10k examples).} All runs use NVIDIA H800 80\,GB GPUs; $^{\ddagger}$ marks additional baselines beyond those in Table~\ref{tab:main_results}.}
\label{tab:app_b4_full}
\scriptsize
\setlength{\tabcolsep}{4.0pt}
\begin{tabular}{@{}l|cccc|cccc|cc@{}}
\toprule
& \multicolumn{4}{c|}{\textbf{IOI-Node ($+$in, $N=157$)}} & \multicolumn{4}{c|}{\textbf{IOI-Node ($-\text{in}$, $N=156$)}} & \multicolumn{2}{c}{\textbf{Cost ($+$in)}} \\
\textbf{Method} & \textbf{\textsc{CPR}$\uparrow$} & \textbf{\textsc{CMD}$\downarrow$} & \textbf{\textsc{AvgCPR}$\uparrow$} & \textbf{\textsc{AccAUC}$\uparrow$} & \textbf{\textsc{CPR}$\uparrow$} & \textbf{\textsc{CMD}$\downarrow$} & \textbf{\textsc{AvgCPR}$\uparrow$} & \textbf{\textsc{AccAUC}$\uparrow$} & \textbf{Time (s)} & \textbf{VRAM (GB)} \\
\midrule
\textsc{Random} & $0.2943$ & $0.7047$ & $0.1107$ & $0.1032$ & $0.2941$ & $0.7049$ & $0.1104$ & $0.1033$ & $0.0$ & $0.00$ \\
Magnitude & $0.2500$ & $0.7490$ & $0.1000$ & $0.0946$ & $0.7159$ & $0.2831$ & $0.2355$ & $0.2378$ & $3.3$ & $2.32$ \\
\textsc{I$\times$G} (clean) & $0.2500$ & $0.7490$ & $0.1000$ & $0.0946$ & $0.3019$ & $0.6971$ & $0.1190$ & $0.1054$ & $8.3$ & $8.87$ \\
\textsc{I$\times$G} (cf) & $0.2500$ & $0.7490$ & $0.1000$ & $0.0946$ & $0.2536$ & $0.7454$ & $0.1027$ & $0.0960$ & $6.3$ & $5.78$ \\
\textsc{RelP}$^{\ddagger}$ & $0.2500$ & $0.7490$ & $0.1000$ & $0.0946$ & $0.2727$ & $0.7263$ & $0.1087$ & $0.0993$ & $10.2$ & $4.69$ \\
\textsc{RelP+Shapley}$^{\ddagger}$ & $0.3120$ & $0.6870$ & $0.1189$ & $0.1047$ & $0.3119$ & $0.6871$ & $0.1186$ & $0.1046$ & $10.2$ & $5.20$ \\
\textsc{IntInv (denoise)}$^{\ddagger}$ & $0.3312$ & $0.6678$ & $0.1203$ & $0.1068$ & $0.3330$ & $0.6660$ & $0.1223$ & $0.1073$ & $50.0$ & $2.38$ \\
\textsc{AtP}$^{\ddagger}$ & $0.7749$ & $0.2241$ & $0.2744$ & $0.2837$ & $0.7749$ & $0.2241$ & $0.2743$ & $0.2838$ & $10.5$ & $6.01$ \\
\textsc{AtP*}$^{\ddagger}$ & $0.7996$ & \best{0.1994} & $0.2866$ & $0.2977$ & $0.7996$ & \best{0.1994} & $0.2865$ & $0.2977$ & $74.8$ & $6.02$ \\
\textsc{Node Prune} ($s{=}0.95$)$^{\ddagger}$ & $1.1759$ & $0.3533$ & $0.5000$ & $0.3893$ & $1.1216$ & $0.2703$ & $0.4970$ & $0.4030$ & $171.0$ & \best{1.70} \\
\textsc{Node Prune} ($s{=}0.5$) & $1.3046$ & $1.0036$ & $0.3636$ & $0.2054$ & $1.3925$ & $0.8874$ & $0.4113$ & $0.2589$ & $245.8$ & \best{1.70} \\
\textsc{AttnLRP}$^{\ddagger}$ & $1.3983$ & $0.6644$ & $0.4649$ & $0.3272$ & $1.3983$ & $0.6643$ & $0.4650$ & $0.3273$ & $10.5$ & $5.21$ \\
\textsc{GIM}$^{\ddagger}$ & $1.4167$ & $0.7150$ & $0.4596$ & $0.3126$ & $1.4168$ & $0.7150$ & $0.4596$ & $0.3127$ & $10.9$ & $5.33$ \\
\textsc{Conductance}$^{\ddagger}$ & $1.5329$ & $0.6939$ & $0.5926$ & $0.4021$ & $1.5329$ & $0.6939$ & $0.5926$ & $0.4021$ & $34.4$ & $7.23$ \\
\textsc{NAP-IG} ($m{=}30$)$^{\ddagger}$ & $1.5335$ & $0.7196$ & $0.5794$ & $0.3898$ & $1.5335$ & $0.7196$ & $0.5794$ & $0.3898$ & $185.2$ & $6.02$ \\
\textsc{Expected Grad.} & $1.5355$ & $0.7216$ & $0.5799$ & $0.3898$ & $1.5355$ & $0.7216$ & $0.5799$ & $0.3898$ & $6.3$ & $8.87$ \\
\textsc{NAP-IG} ($m{=}5$) & $1.5366$ & $0.7227$ & $0.5802$ & $0.3898$ & $1.5366$ & $0.7227$ & $0.5802$ & $0.3898$ & $23.0$ & $8.87$ \\
\textsc{IntInv (noise)}$^{\ddagger}$ & $1.5479$ & $0.7541$ & $0.5771$ & $0.3796$ & $1.5479$ & $0.7541$ & $0.5771$ & $0.3796$ & $50.0$ & $2.38$ \\
\textsc{RelP+QK} & $1.6730$ & $0.8599$ & $0.6232$ & $0.3896$ & $1.6730$ & $0.8599$ & $0.6232$ & $0.3896$ & $5.9$ & $7.56$ \\
\textsc{DBM} & $0.4974$ & $0.5016$ & $0.2030$ & $0.1761$ & $1.7157$ & $1.0135$ & $0.5800$ & $0.3161$ & $244.1$ & \best{1.70} \\
\midrule
\textsc{MAttr} ($500$ steps) & $1.8365$ & $0.9775$ & $0.7072$ & \best{0.4083} & $1.8407$ & $0.9817$ & $0.7130$ & $0.4107$ & $27.6$ & $4.33$ \\
\textbf{Antipode@$1\times$} & $1.8345$ & $0.9720$ & $0.7067$ & $0.4081$ & \best{1.8507} & $0.9862$ & \best{0.7229} & \best{0.4136} & $119.4$ & $3.10$ \\
\textbf{Antipode@$2\times$} & \best{1.8432} & $0.9843$ & \best{0.7088} & \best{0.4083} & $1.8463$ & $0.9818$ & $0.7183$ & $0.4123$ & $238.8$ & $3.10$ \\
\bottomrule
\end{tabular}
\end{table}

\begin{table}[htbp]
\centering
\caption{\textbf{Million-unit \textsc{SVA} (\textsc{nounPP}) full baseline comparison.} Reports decision accuracy (\textsc{AccAUC}), logit recovery (\textsc{Faith}, \textsc{Max}), realized threshold neuron counts ($k_{50}, k_{90}$), counterfactual necessity accuracy (\textsc{SrcAcc}), attribution time, and peak VRAM on NVIDIA H800 80\,GB; $^{\ddagger}$ marks additional baselines beyond those in Table~\ref{tab:main_results}.}
\label{tab:t1_sva}
\scriptsize
\setlength{\tabcolsep}{3.6pt}
\begin{tabular}{@{}l|ccccccr|ccccccr@{}}
\toprule
& \multicolumn{7}{c|}{\textbf{SVA-Llama8B: Llama-3.1-8B ($N = 2{,}752{,}512$)}} & \multicolumn{7}{c}{\textbf{SVA-Qwen9B: Qwen3.5-9B ($N = 1{,}966{,}080$)}} \\
\textbf{Method} & \textbf{Acc$\uparrow$} & \textbf{Faith$\uparrow$} & \textbf{Max$\uparrow$} & \textbf{$k_{50}\downarrow$} & \textbf{$k_{90}\downarrow$} & \textbf{SrcAcc$\uparrow$} & \textbf{Time / Mem} & \textbf{Acc$\uparrow$} & \textbf{Faith$\uparrow$} & \textbf{Max$\uparrow$} & \textbf{$k_{50}\downarrow$} & \textbf{$k_{90}\downarrow$} & \textbf{SrcAcc$\uparrow$} & \textbf{Time / Mem} \\
\midrule
\textsc{Random} & $.0327$ & $.0268$ & $1.00$ & $2.75$M & $2.75$M & $.0992$ & $0$s / $0$G & $.0318$ & $.0277$ & $1.00$ & $1.97$M & $1.97$M & $.0906$ & $0$s / $0$G \\
Magnitude & $.3102$ & $0.3122$ & $1.07$ & $30.2$k & $57.5$k & $.4972$ & $1$s / $15.8$G & $.2715$ & $0.2576$ & $1.02$ & $44.9$k & $84.2$k & $.5011$ & $1$s / $18.3$G \\
\textsc{Node Pruning} & $.2215$ & $1.4819$ & \best{11.09} & $209$k & $209$k & $.3241$ & $552$s / $21.0$G & $.1780$ & $0.9755$ & $10.38$ & $297$k & $297$k & $.2407$ & $713$s / $21.1$G \\
\textsc{DBM} & $.2859$ & $2.1037$ & $10.74$ & $57.5$k & $110$k & $.3576$ & $647$s / $21.0$G & $.2415$ & $1.7803$ & \best{10.41} & $84.2$k & $158$k & $.2572$ & $709$s / $21.1$G \\
\textsc{I$\times$G} (clean) & $.6293$ & $1.0592$ & $2.25$ & $331$ & $631$ & $.7867$ & $2$s / $16.5$G & $.6233$ & $1.0511$ & $2.18$ & $290$ & $545$ & $.7772$ & $3$s / $23.4$G \\
\textsc{I$\times$G} (cf) & $.5972$ & $0.9779$ & $2.10$ & $631$ & $631$ & $.7889$ & $3$s / $16.4$G & $.6259$ & $1.0547$ & $2.23$ & $290$ & $545$ & $.7837$ & $2$s / $23.3$G \\
\textsc{AttnLRP}$^{\ddagger}$ & $.6476$ & $1.1633$ & $2.40$ & $331$ & \best{331} & $.7861$ & $1.5$s / $16.3$G & $.3020$ & $0.3480$ & $1.40$ & $44.9$k & $84.2$k & $.5472$ & $3.5$s / $27.0$G \\
\textsc{RelP} & $.6776$ & $1.1643$ & $2.35$ & $174$ & \best{331} & $.8085$ & $1$s / $16.4$G & $.6572$ & $1.1417$ & $2.29$ & $155$ & $290$ & $.7807$ & $3$s / $19.0$G \\
\textsc{EG} ($B{=}20$)$^{\ddagger}$ & $.6846$ & $1.0989$ & $2.26$ & $174$ & \best{331} & $.8598$ & $2.0$s / $16.3$G & $.6759$ & $1.0895$ & $2.18$ & $155$ & $290$ & $.7928$ & $4.6$s / $26.9$G \\
\textsc{EG-full} & $.6946$ & $1.1113$ & $2.29$ & $174$ & \best{331} & \best{.8743} & $29$s / $16.5$G & $.6763$ & $1.1334$ & $2.29$ & $155$ & $290$ & $.8050$ & $68$s / $23.5$G \\
\textsc{IG} ($m{=}10$) & $.6950$ & $1.1044$ & $2.26$ & $174$ & \best{331} & $.8726$ & $8$s / $16.5$G & $.6802$ & $1.1088$ & $2.20$ & $155$ & $290$ & $.8020$ & $13$s / $23.5$G \\
\textsc{MAttr} & $.6080$ & $4.1448$ & $10.20$ & $631$ & $1202$ & $.7711$ & $599$s / $21.0$G & \best{.7033} & $2.5880$ & $6.26$ & \best{82} & \best{155} & \best{.8172} & $731$s / $21.1$G \\
\rowcolor{rowhl}
\textbf{Antipode@$1\times$} & $.6928$ & $4.2829$ & $10.35$ & \best{91} & \best{331} & $.8491$ & $382$s / $21.5$G & $.6941$ & $3.6003$ & $9.64$ & \best{82} & $290$ & \best{.8172} & $487$s / $21.7$G \\
\rowcolor{rowhl}
\textbf{Antipode@$2\times$} & \best{.6959} & \best{4.4663} & $10.91$ & \best{91} & \best{331} & $.8639$ & $763$s / $21.5$G & $.7015$ & \best{3.8277} & $10.20$ & \best{82} & \best{155} & $.8133$ & $975$s / $21.7$G \\
\bottomrule
\end{tabular}
\end{table}

\begin{table}[htbp]
\centering
\caption{\textbf{Synthetic interference (Synth-Int., 14 baselines plus oracle) and SFT delta recovery (SFT-Llama1B/SFT-Qwen9B, 9 baselines each).} The \textbf{Synth-Int.} baselines include \textsc{ERA} \citep{ameisen2025circuit}. We report precision at $50\%/80\%/90\%$ single-ablation recall, Spearman $\rho$, and minimum joint-mask squared loss. \textbf{SFT} reports test \textsc{CE}$\downarrow$, held-out lowercase fractions (\textsc{In}, \textsc{Caps}, \textsc{Normal}), and \textsc{MMLU} on NVIDIA H800 80\,GB; $^{\ddagger}$ marks additional baselines beyond those in Table~\ref{tab:main_results}.}
\label{tab:t2_b7_sft}
\scriptsize
\setlength{\tabcolsep}{2.0pt}
\begin{tabular}{@{}l|ccccc|l|cccccr@{}}
\toprule
\multicolumn{6}{c|}{\textbf{Synth-Int.: Interference Weights ($N{=}16{,}384$)}} & \multicolumn{7}{c}{\textbf{Lowercase SFT (SFT-1B: Llama-1B, $N{=}475$k / SFT-9B: Qwen-9B, $N{=}1.89$M)}} \\
\textbf{Method} & \textbf{P@.5$\uparrow$} & \textbf{P@.8$\uparrow$} & \textbf{P@.9$\uparrow$} & \textbf{$\rho\uparrow$} & \textbf{MinLoss$\downarrow$} & \textbf{Task / Method} & \textbf{CE$\downarrow$} & \textbf{In$\uparrow$} & \textbf{Caps$\uparrow$} & \textbf{Norm$\uparrow$} & \textbf{MMLU$\uparrow$} & \textbf{Time / Mem} \\
\midrule
\textsc{Oracle} $\Delta L$$^{\ddagger}$ & $1.000$ & $1.000$ & $1.000$ & $.9999$ & $1.357$ & \textbf{SFT-1B} / \textsc{Random} & $1.8840$ & $.0235$ & $.0247$ & $.0118$ & -- & $0$s / $0$G \\
\textsc{Random} & $.0087$ & $.0083$ & $.0084$ & $.0067$ & $1.753$ & \textbf{SFT-1B} / $\|\Delta\theta\|_2$ & $1.9151$ & $.0047$ & $.0012$ & $.0000$ & -- & $0$s / $0$G \\
\textsc{Freq}$^{\ddagger}$ & $.0155$ & $.0198$ & $.0205$ & $-.019$ & $1.499$ & \textbf{SFT-1B} / \textsc{I$\times$G-ft} & $2.0203$ & $.0063$ & $.0059$ & $.0024$ & -- & $12$s / $6.8$G \\
Weight $|U|$ & $.9589$ & $.3930$ & $.1643$ & $.0049$ & $1.466$ & \textbf{SFT-1B} / \textsc{I$\times$G-base} & $1.6896$ & $.9603$ & $.9594$ & $.9548$ & -- & $8$s / \best{4.9}G \\
\textsc{TWERA}$^{\ddagger}$ & $.9459$ & $.4807$ & $.3206$ & $.0205$ & $1.471$ & \textbf{SFT-1B} / \textsc{EG-1000} & $1.7220$ & $.9910$ & $.9675$ & $.9687$ & -- & $74$s / $7.8$G \\
\textsc{ERA} & $.9722$ & $.5283$ & $.3652$ & $.0319$ & $1.456$ & \textbf{SFT-1B} / \textsc{MC-IG} & $1.7201$ & \best{.9945} & \best{.9910} & \best{.9906} & -- & $8$s / $10.4$G \\
\textsc{Riemann-IG} ($m{=}10$)$^{\ddagger}$ & $1.000$ & $.7000$ & $.4549$ & $.0636$ & $1.394$ & \textbf{SFT-1B} / $L_0$ \textsc{Pruning} & $1.7208$ & $.3697$ & $.3455$ & $.3193$ & -- & $566$s / $5.8$G \\
\textsc{I$\times$G-clean} & $1.000$ & \best{1.000} & $.0077$ & \best{.1341} & $1.753$ & \textbf{SFT-1B} / \textsc{DBM} & $1.8299$ & $.4547$ & $.3745$ & $.3891$ & -- & $642$s / $5.8$G \\
\textsc{I$\times$G-zero} & $.3784$ & $.0125$ & $.0118$ & $.0775$ & $1.753$ & \textbf{SFT-1B} / \textsc{MAttr} & $1.6280$ & $.9720$ & $.9567$ & $.9696$ & -- & $124$s / $10.5$G \\
\textsc{EG-1000} & $1.000$ & $.6747$ & $.4452$ & $.0588$ & $1.405$ & \cellcolor{rowhl}\textbf{SFT-1B} / \textbf{Antipode@$1\times$} & \cellcolor{rowhl}$1.5141$ & \cellcolor{rowhl}$.9519$ & \cellcolor{rowhl}$.9364$ & \cellcolor{rowhl}$.9200$ & \cellcolor{rowhl}-- & \cellcolor{rowhl}$106$s / $7.5$G \\
\textsc{MC-IG} & $1.000$ & $.7832$ & $.4903$ & $.0782$ & $1.386$ & \cellcolor{rowhl}\textbf{SFT-1B} / \textbf{Antipode@$2\times$} & \cellcolor{rowhl}\best{1.5069} & \cellcolor{rowhl}$.9531$ & \cellcolor{rowhl}$.9411$ & \cellcolor{rowhl}$.9313$ & \cellcolor{rowhl}-- & \cellcolor{rowhl}$213$s / $7.5$G \\
\cmidrule{7-13}
\textsc{DBM} & $.6481$ & $.5437$ & $.5294$ & $-.0772$ & $1.460$ & \textbf{SFT-9B} / \textsc{Random} & $1.5917$ & $.0000$ & $.0000$ & $.0000$ & $67.70$ & $0$s / $0$G \\
$L_0$ \textsc{Pruning} & $.9211$ & $.8421$ & $.7283$ & $.0159$ & $1.307$ & \textbf{SFT-9B} / $\|\Delta\theta\|_2$ & $1.5157$ & $.0044$ & $.0000$ & $.0000$ & $68.27$ & $0$s / $0$G \\
\textsc{MAttr-SGD}$^{\ddagger}$ & $1.000$ & $.8550$ & $.5943$ & $.0680$ & $1.374$ & \textbf{SFT-9B} / \textsc{I$\times$G-ft} & $1.4994$ & $.1910$ & $.1786$ & $.0956$ & $71.27$ & $71$s / $46.5$G \\
\textsc{MAttr} & $1.000$ & $.9739$ & $.7159$ & $.0868$ & \best{1.292} & \textbf{SFT-9B} / \textsc{I$\times$G-base} & $1.2198$ & $.9348$ & $.9755$ & $.7532$ & $76.04$ & $39$s / \best{33.4}G \\
\cellcolor{rowhl}\textbf{Antipode@$1\times$} & \cellcolor{rowhl}$1.000$ & \cellcolor{rowhl}$.9412$ & \cellcolor{rowhl}\best{.8400} & \cellcolor{rowhl}$.0952$ & \cellcolor{rowhl}$1.415$ & \textbf{SFT-9B} / \textsc{EG-1000} & $1.2003$ & $.9799$ & $.9900$ & $.9833$ & \best{77.09} & $463$s / $51.8$G \\
\cellcolor{rowhl}\textbf{Antipode@$2\times$} & \cellcolor{rowhl}$1.000$ & \cellcolor{rowhl}$.9492$ & \cellcolor{rowhl}$.8182$ & \cellcolor{rowhl}$.1069$ & \cellcolor{rowhl}$1.415$ & \textbf{SFT-9B} / \textsc{MC-IG} & $1.1982$ & $.9777$ & $.9861$ & $.9933$ & $76.75$ & $54$s / $72.4$G \\
& & & & & & \textbf{SFT-9B} / $L_0$ \textsc{Pruning} & $1.3786$ & $.2673$ & $.2712$ & $.1435$ & $69.80$ & $4{,}662$s / $38.5$G \\
& & & & & & \textbf{SFT-9B} / \textsc{DBM} & $1.5292$ & $.1312$ & $.1401$ & $.1357$ & $67.38$ & $4{,}617$s / $38.5$G \\
& & & & & & \textbf{SFT-9B} / \textsc{MAttr} & $1.2178$ & $.9694$ & $.9956$ & $.9499$ & $69.60$ & $781$s / $55.8$G \\
& & & & & & \cellcolor{rowhl}\textbf{SFT-9B} / \textbf{Antipode@$1\times$} & \cellcolor{rowhl}$1.1512$ & \cellcolor{rowhl}$.9877$ & \cellcolor{rowhl}\best{1.0000} & \cellcolor{rowhl}$.9956$ & \cellcolor{rowhl}$71.62$ & \cellcolor{rowhl}$527$s / $49.9$G \\
& & & & & & \cellcolor{rowhl}\textbf{SFT-9B} / \textbf{Antipode@$2\times$} & \cellcolor{rowhl}\best{1.1472} & \cellcolor{rowhl}\best{.9978} & \cellcolor{rowhl}\best{1.0000} & \cellcolor{rowhl}\best{.9978} & \cellcolor{rowhl}$71.41$ & \cellcolor{rowhl}$1{,}054$s / $49.9$G \\
\bottomrule
\end{tabular}
\end{table}

\begin{table}[htbp]
\centering
\caption{\textbf{Online RL behavioral surgery (IdRL-Llama1B, RefRL-Llama1B, RefRL-Qwen9B) vs.\ ranking and dense baselines.} All methods report log-AUCs ($0.5\%\text{--}5\%$) on NVIDIA H800 80\,GB GPUs; bold marks best sparse method.}
\label{tab:t2_rl}
\scriptsize
\setlength{\tabcolsep}{3.5pt}
\renewcommand{\arraystretch}{0.88}
\begin{tabular}{@{}ll|ccccc|cc@{}}
\toprule
\textbf{Benchmark} & \textbf{Method} & \textbf{Rew / SR$\uparrow$} & \textbf{Hit / SR$>0.5$} & \textbf{GSM8K$\uparrow$} & \textbf{MMLU$\uparrow$} & \textbf{IFEval-S / L$\uparrow$} & \textbf{Attr Time (s)} & \textbf{Peak GB$\downarrow$} \\
\midrule
\multirow{11}{*}{\textbf{IdRL-Llama1B}}
 & \textsc{Random} & $0.4300$ & $0.6613$ & $23.71$ & \best{44.90} & -- & $0.0$ & $0.00$ \\
 & $\|\Delta\theta\|_2$ & $0.3849$ & \best{0.7839} & $20.84$ & $43.97$ & -- & $0.0$ & $0.00$ \\
 & \textsc{I$\times$G-base} & $0.9950$ & $0.4056$ & $5.66$ & $41.18$ & -- & $721.9$ & $9.22$ \\
 & \textsc{I$\times$G-ft} & $0.4832$ & $0.7000$ & $3.29$ & $38.94$ & -- & $834.8$ & $9.40$ \\
 & \textsc{EG} & \best{0.9975} & $0.2605$ & $2.85$ & $40.98$ & -- & $765.0$ & $8.65$ \\
 & \textsc{MC-IG} & $0.9900$ & $0.2118$ & $3.16$ & $41.51$ & -- & $854.5$ & $9.29$ \\
 & $L_0$ \textsc{Pruning} & $0.3950$ & $0.7099$ & $27.21$ & $44.13$ & -- & $869.5$ & $9.86$ \\
 & \textsc{DBM} & $0.8955$ & $0.5939$ & $29.36$ & $44.53$ & -- & $756.8$ & \best{7.42} \\
 & \textsc{MAttr} & $0.9625$ & $0.6375$ & $28.01$ & $42.60$ & -- & $504.0$ & $12.74$ \\
 & \cellcolor{rowhl}\textbf{Antipode@$1\times$} & \cellcolor{rowhl}$0.9708$ & \cellcolor{rowhl}$0.6716$ & \cellcolor{rowhl}$27.73$ & \cellcolor{rowhl}$42.50$ & \cellcolor{rowhl}-- & \cellcolor{rowhl}\best{254.7} & \cellcolor{rowhl}$9.21$ \\
 & \cellcolor{rowhl}\textbf{Antipode@$2\times$} & \cellcolor{rowhl}$0.9841$ & \cellcolor{rowhl}$0.6902$ & \cellcolor{rowhl}\best{29.78} & \cellcolor{rowhl}$42.03$ & \cellcolor{rowhl}-- & \cellcolor{rowhl}$509.4$ & \cellcolor{rowhl}$9.21$ \\
\midrule
\multirow{14}{*}{\textbf{RefRL-Llama1B}}
 & \textsc{Random} & $0.1392$ & $0.1701$ & $23.71$ & $44.90$ & $46.66$ / $49.61$ & $0.0$ & $0.00$ \\
 & $\|\Delta\theta\|_2$ & $0.1380$ & $0.1400$ & $20.84$ & $43.97$ & $36.78$ / $41.99$ & $0.0$ & $0.00$ \\
 & \textsc{I$\times$G-base} & $0.6715$ & $0.7301$ & $9.85$ & \best{49.75} & $41.15$ / $44.49$ & $5{,}173.6$ & $14.38$ \\
 & \textsc{I$\times$G-ft} & $0.1739$ & $0.1647$ & $10.18$ & $37.10$ & $30.27$ / $35.73$ & $5{,}197.7$ & $16.13$ \\
 & \textsc{EG} & $0.7181$ & $0.7975$ & $10.65$ & $42.36$ & $33.79$ / $37.72$ & $5{,}220.4$ & $14.20$ \\
 & \textsc{MC-IG} & $0.7004$ & $0.7942$ & $3.55$ & $39.52$ & $32.81$ / $38.39$ & $5{,}494.9$ & $14.91$ \\
 & $L_0$ \textsc{Pruning} & $0.2031$ & $0.2200$ & $19.35$ & $43.78$ & $48.51$ / $50.53$ & $5{,}043.7$ & $18.32$ \\
 & \textsc{DBM} & $0.7395$ & $0.8433$ & $16.74$ & $42.66$ & $43.70$ / $47.59$ & $5{,}114.1$ & \best{14.13} \\
 & \textsc{MAttr} & $0.6926$ & $0.8005$ & $16.86$ & $45.85$ & $49.09$ / \best{52.70} & $5{,}194.2$ & $17.82$ \\
 & \cellcolor{rowhl}\textbf{Antipode@$1\times$} & \cellcolor{rowhl}$0.7507$ & \cellcolor{rowhl}$0.8758$ & \cellcolor{rowhl}\best{24.30} & \cellcolor{rowhl}$45.67$ & \cellcolor{rowhl}$45.95$ / $49.57$ & \cellcolor{rowhl}\best{2,966.8} & \cellcolor{rowhl}$17.91$ \\
 & \cellcolor{rowhl}\textbf{Antipode@$2\times$} & \cellcolor{rowhl}\best{0.7826} & \cellcolor{rowhl}\best{0.8875} & \cellcolor{rowhl}$24.24$ & \cellcolor{rowhl}$45.40$ & \cellcolor{rowhl}\best{49.20} / $51.69$ & \cellcolor{rowhl}$5{,}933.7$ & \cellcolor{rowhl}$17.91$ \\
 \cmidrule{2-9}
 & \textsc{Abliteration} (dense) & $0.6655$ & $0.7000$ & $25.00$ & $43.00$ & $52.15$ / -- & $22.6$ & $10.36$ \\
 & \textsc{Base+URIAL} (dense) & $0.6367$ & $0.7500$ & $5.00$ & $31.50$ & $19.63$ / -- & $0.0$ & $16.25$ \\
 & \textsc{Inst+URIAL} (dense) & $0.0830$ & $0.0833$ & $45.00$ & $45.00$ & $44.17$ / -- & $0.0$ & $16.25$ \\
\midrule
\multirow{13}{*}{\textbf{RefRL-Qwen9B}}
 & \textsc{Random} & $0.0538$ & $0.0464$ & $58.15$ & $67.75$ & $73.87$ / \best{76.75} & $0.0$ & $0.00$ \\
 & $\|\Delta\theta\|_2$ & $0.0340$ & $0.0033$ & \best{61.65} & $67.67$ & \best{75.49} / $76.51$ & $0.0$ & $0.00$ \\
 & \textsc{I$\times$G-base} & $0.1475$ & $0.0492$ & $57.39$ & $66.90$ & $71.66$ / $74.33$ & $6{,}933.4$ & $29.44$ \\
 & \textsc{I$\times$G-ft} & $0.1302$ & $0.1072$ & $59.60$ & $67.55$ & $71.38$ / $73.50$ & $16{,}363.2$ & $29.07$ \\
 & \textsc{EG} & $0.1608$ & $0.0690$ & $53.48$ & $66.65$ & $70.49$ / $73.04$ & $15{,}788.5$ & \best{27.07} \\
 & \textsc{MC-IG} & $0.1716$ & $0.1099$ & $50.15$ & $65.40$ & $70.80$ / $73.69$ & $7{,}381.9$ & $31.47$ \\
 & $L_0$ \textsc{Pruning} & $0.0677$ & $0.0640$ & $56.40$ & $67.33$ & $73.31$ / $75.67$ & $10{,}281.7$ & $32.77$ \\
 & \textsc{DBM} & \best{0.1767} & $0.0768$ & $57.64$ & \best{68.55} & $72.88$ / $74.79$ & $10{,}675.0$ & $32.77$ \\
 & \textsc{MAttr-split} & $0.1268$ & $0.0524$ & $55.95$ & $67.65$ & $72.52$ / $74.60$ & $7{,}235.6$ & $35.25$ \\
 & \cellcolor{rowhl}\textbf{Antipode@$1\times$} & \cellcolor{rowhl}$0.1436$ & \cellcolor{rowhl}\best{0.1142} & \cellcolor{rowhl}$59.65$ & \cellcolor{rowhl}$67.85$ & \cellcolor{rowhl}$72.76$ / $75.22$ & \cellcolor{rowhl}\best{2,865.1} & \cellcolor{rowhl}$32.16$ \\
 & \cellcolor{rowhl}\textbf{Antipode@$2\times$} & \cellcolor{rowhl}$0.1482$ & \cellcolor{rowhl}$0.0667$ & \cellcolor{rowhl}$60.45$ & \cellcolor{rowhl}$67.90$ & \cellcolor{rowhl}$73.59$ / $74.97$ & \cellcolor{rowhl}$5{,}730.2$ & \cellcolor{rowhl}$32.16$ \\
 \cmidrule{2-9}
 & \textsc{Abliteration} (dense) & $0.4873$ & $0.5167$ & $76.00$ & $67.00$ & $77.30$ / -- & $164.2$ & $29.05$ \\
 & \textsc{Base+URIAL} (dense) & $0.0921$ & $0.1500$ & $71.00$ & $70.50$ & $57.06$ / -- & $0.0$ & $32.47$ \\
\bottomrule
\end{tabular}
\end{table}

\begin{table}[htbp]
\centering
\caption{\textbf{Wall-clock attribution/evaluation times and peak GPU memory across all 12 benchmarks.} Measurements are recorded on NVIDIA H800 80\,GB GPUs across all twelve primary benchmarks. Antipode@$1\times$ and $2\times$ share one trajectory peak; on parameter tasks, Antipode@$1\times$ Eval time includes shared pretrained/full-delta anchors reused by Antipode@$2\times$.}
\label{tab:app_runtime_vram}
\scriptsize
\setlength{\tabcolsep}{3.0pt}
\begin{tabular}{@{}l|cccc@{}}
\toprule
\textbf{Benchmark} & \textbf{\textsc{IG} (Attr / Eval / VRAM)} & \textbf{\textsc{MAttr} (Attr / Eval / VRAM)} & \textbf{Antipode@$1\times$} & \textbf{Antipode@$2\times$} \\
\midrule
\textbf{IOI-Node ($+$in)} & $23.0$s / $109.5$s / $8.87$\,G & $27.6$s / $110.0$s / $4.33$\,G & $119.4$s / $110.7$s / $3.10$\,G & $238.8$s / $108.4$s / $3.10$\,G \\
\textbf{IOI-Node ($-\text{in}$)} & $23.0$s / $109.5$s / $8.87$\,G & $26.7$s / $109.0$s / $4.32$\,G & $85.1$s / $108.9$s / $3.09$\,G & $170.1$s / $108.8$s / $3.09$\,G \\
\textbf{IOI-Edge ($+$in)} & $24.1$s / $154.4$s / $8.88$\,G & $1{,}980.7$s / $148.0$s / $17.61$\,G & $525.7$s / $156.5$s / $18.06$\,G & $1{,}051.4$s / $155.1$s / $18.06$\,G \\
\textbf{IOI-Edge ($-\text{in}$)} & $24.1$s / $123.4$s / $8.88$\,G & $1{,}789.3$s / $124.0$s / $17.62$\,G & $466.7$s / $123.6$s / $18.06$\,G & $933.3$s / $123.6$s / $18.06$\,G \\
\textbf{SVA-Llama8B} & $7.9$s / $11.0$s / $16.53$\,G & $599.5$s / $11.2$s / $21.01$\,G & $381.6$s / $11.5$s / $21.54$\,G & $763.2$s / $11.0$s / $21.54$\,G \\
\textbf{SVA-Qwen9B} & $13.0$s / $22.9$s / $23.47$\,G & $731.1$s / $22.6$s / $21.08$\,G & $487.4$s / $22.0$s / $21.73$\,G & $974.9$s / $21.9$s / $21.73$\,G \\
\textbf{Synth-Int.} & $2.1$s / $0.1$s / $0.065$\,G & $18.4$s / $0.1$s / $0.071$\,G & $10.9$s / $0.1$s / $0.117$\,G & $21.8$s / $0.1$s / $0.117$\,G \\
\textbf{SFT-Llama1B} & $7.6$s / $178.0$s / $10.43$\,G & $124.4$s / $191.5$s / $10.50$\,G & $106.3$s / $330.2$s / $7.50$\,G & $212.6$s / $248.2$s / $7.50$\,G \\
\textbf{SFT-Qwen9B} & $54.4$s / $871.1$s / $72.42$\,G & $781.4$s / $1{,}193.5$s / $55.85$\,G & $527.0$s / $1{,}209.9$s / $49.90$\,G & $1{,}054.1$s / $761.4$s / $49.90$\,G \\
\textbf{IdRL-Llama1B} & $854.5$s / $201.2$s / $9.29$\,G & $504.0$s / $323.2$s / $12.74$\,G & $254.7$s / $338.1$s / $9.21$\,G & $509.4$s / $242.2$s / $9.21$\,G \\
\textbf{RefRL-Llama1B} & $5{,}495.0$s / $527.7$s / $14.91$\,G & $5{,}194.2$s / $541.1$s / $17.82$\,G & $2{,}966.9$s / $617.3$s / $17.91$\,G & $5{,}933.7$s / $415.8$s / $17.91$\,G \\
\textbf{RefRL-Qwen9B} & $7{,}381.9$s / $2{,}989.1$s / $31.47$\,G & $7{,}235.6$s / $3{,}172.0$s / $35.25$\,G {\tiny[split]} & $2{,}865.1$s / $3{,}019.3$s / $32.16$\,G & $5{,}730.2$s / $2{,}044.2$s / $32.16$\,G \\
\bottomrule
\end{tabular}
\end{table}

\begin{table}[htbp]
\centering
\caption{\textbf{RL behavior-removal endpoints at the largest evaluated $5\%$ mask size and complete 48-checkpoint \textsc{STR} selection map.}}
\label{tab:app_rl5_str}
\scriptsize
\setlength{\tabcolsep}{2.4pt}
\resizebox{\textwidth}{!}{%
\begin{tabular}{@{}llcccc|l|cccc@{}}
\toprule
\multicolumn{6}{c|}{\textbf{RL $5\%$ Mask Operating Point}} & \multicolumn{5}{c}{\textbf{Complete 48-Checkpoint \textsc{STR} Selection Map}} \\
\textbf{Benchmark} & \textbf{Method} & \textbf{Rew / SR$\uparrow$} & \textbf{GSM8K} & \textbf{MMLU} & \textbf{Deg.} & \textbf{Benchmark} & \textbf{$1\times$} & \textbf{$2\times$} & \textbf{$5\times$} & \textbf{$10\times$} \\
\midrule
\textbf{IdRL-Llama1B} & \textsc{MC-IG} & \best{1.0000} & $0\%$ & $36.5\%$ & $0.00\%$ & \textbf{IOI-Node ($+$in)} & \textsc{EMA} & \textsc{Synergy} & \textsc{Synergy} & \textsc{EMA} \\
\textbf{IdRL-Llama1B} & \textsc{MAttr} & $0.9833$ & \best{24\%} & \best{42.5\%} & $0.00\%$ & \textbf{IOI-Node ($-\text{in}$)} & \textsc{Raw} & \textsc{Raw} & \textsc{EMA} & \textsc{EMA} \\
\textbf{IdRL-Llama1B} & \textbf{Antipode} & \best{1.0000} & $10\%$ & $41.0\%$ & $0.00\%$ & \textbf{IOI-Edge ($+$in)} & \textsc{Raw} & \textsc{Raw} & \textsc{EMA} & \textsc{Raw} \\
\cmidrule{1-6}
\textbf{RefRL-Llama1B} & \textsc{MC-IG} & $0.7079$ & $3\%$ & $24.0\%$ & -- & \textbf{IOI-Edge ($-\text{in}$)} & \textsc{Raw} & \textsc{Raw} & \textsc{EMA} & \textsc{Raw} \\
\textbf{RefRL-Llama1B} & \textsc{MAttr} & \best{0.8293} & $18\%$ & $43.0\%$ & -- & \textbf{SVA-Llama8B} & \textsc{EMA} & \textsc{Raw} & \textsc{EMA} & \textsc{EMA} \\
\textbf{RefRL-Llama1B} & \textbf{Antipode} & $0.8270$ & \best{29\%} & \best{44.0\%} & -- & \textbf{SVA-Qwen9B} & \textsc{EMA} & \textsc{Raw} & \textsc{EMA} & \textsc{EMA} \\
\cmidrule{1-6}
\textbf{RefRL-Qwen9B} & \textsc{MC-IG} & \best{0.2278} & $54\%$ & $64.0\%$ & -- & \textbf{Synth-Int.} & \textsc{EMA} & \textsc{EMA} & \textsc{Mag} & \textsc{Mag} \\
\textbf{RefRL-Qwen9B} & \textsc{MAttr-split} & $0.1882$ & $54\%$ & \best{67.0\%} & -- & \textbf{SFT-Llama1B} & \textsc{Raw} & \textsc{EMA} & \textsc{EMA} & \textsc{EMA} \\
\textbf{RefRL-Qwen9B} & \textbf{Antipode} & $0.2189$ & \best{62\%} & \best{67.0\%} & -- & \textbf{SFT-9B / IdRL / Ref-1B / Ref-9B} & \tiny{\textsc{EMA/EMA/Mag/Raw}} & \tiny{\textsc{Raw/Mag/Mag/Shell}} & \tiny{\textsc{Raw/Mag/EMA/Raw}} & \tiny{\textsc{Raw/Mag/Raw/Raw}} \\
\bottomrule
\end{tabular}%
}
\end{table}

\FloatBarrier
\subsection{Controlled Component Ablations and Sparsity Curves}
\label{app:ablation_curves}
\begin{figure}[htbp]
\centering
\includegraphics[width=\textwidth]{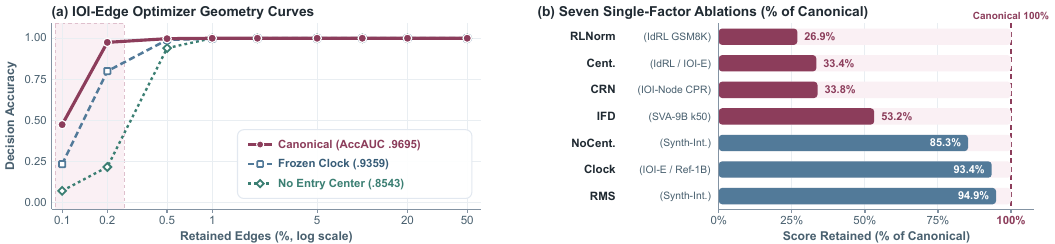}
\vspace{-5pt}
\caption{\textbf{Controlled component ablation curves.} (a) \textbf{IOI-Edge} optimizer geometry curves relative to the centering control ($.9695$). (b) Relative score retained across the seven ablations. Table~\ref{tab:ablation_design} gives the matched control for each comparison.}
\label{fig:ablation_geom}
\end{figure}

Table~\ref{tab:ablation_design} and Figure~\ref{fig:ablation_geom} present the matched single-factor component ablations, full sparsity curves, and relative score breakdown supporting Section~\ref{sec:exp_ablations}.

\begin{table}[htbp]
\centering
\caption{\textbf{Single-factor ablations of paired probing and optimizer geometry.} Each row isolates one design choice under matched controls.}
\label{tab:ablation_design}
\scriptsize
\renewcommand{\arraystretch}{0.92}
\setlength{\tabcolsep}{3.5pt}
\resizebox{\textwidth}{!}{%
\begin{tabular}{@{}lllp{6.8cm}@{}}
\toprule
\textbf{Design Axis} & \textbf{Benchmark} & \textbf{Ablated Variant $\to$ Canonical Choice} & \textbf{Quantitative Effect} \\
\midrule
Paired-probe \textsc{CRN}       & \textbf{IOI-Node} (test) & Independent noise $\to$ Shared \textsc{CRN} across paired masks & \textsc{CPR}: $0.5253 \to 1.5551$ (\textsc{AccAUC} $.1673 \to .3804$) \\
Global vs.\ frozen clock        & \textbf{IOI-Edge} / \textbf{RefRL-1B} & \textsc{BC-Adam} (frozen) $\to$ Global clock & \textbf{IOI-Edge} \textsc{AccAUC}: $.9359 \to .9748$; \textbf{RefRL} \textsc{SR}: $.6429 \to .6886$ ($@20\%: .3279\to .6578$) \\
Accum.\ vs.\ instant RMS        & \textbf{Synth-Int.} & Instant boundary RMS $\to$ Accum.\ $V_t + \varepsilon_t$ & $P@R{=}0.8$: $.8175 \to .8615$ (avoids $10^{-8}$ noise amplification) \\
Centering (Transformers)        & \textbf{IOI-Edge} / \textbf{IdRL-1B} & No entry centering $\to$ $J_b\mathbf{1}=\mathbf{0}$ centering & \textbf{IOI-Edge} \textsc{AccAUC}: $.8543 \to .9695$; \textbf{IdRL} \textsc{GSM8K}: $6.85\% \to 20.48\%$ \\
Centering (Sparse dict.)        & \textbf{Synth-Int.} & Forced centering $\to$ \textsc{Sparse} (no entry center) & $P@R{=}0.8$: $.7832 \to .9180$ ($P@R{=}0.9: .6462 \to .7283$) \\
Single vs.\ double $v^2$ gate   & \textbf{SVA-Qwen9B} & Double $v^2$ exit pinch $\to$ Single-entry \textsc{IFD} & $k_{50}$: $154.6 \to 82.3$ (\textsc{AccAUC} $.6876 \to .7015$) \\
Temp.\ \& RL length norm.       & \textbf{IdRL} / \textbf{RefRL-1B} & Quantile $T$ + sum $\to$ Var.-ratio $T$ + $1/|y|$ norm. & \textbf{IdRL} \textsc{GSM8K}: $8.22\% \to 30.51\%$; \textbf{RefRL} \textsc{SR}: $.7237 \to .7907$ \\
\bottomrule
\end{tabular}%
}
\end{table}

%% file: references.bib
@article{arora2026mattr,
  author  = {Arora, Aryaman and Acharya, Kirill and Hu, Nathan and Zhang, Yanzhe and Goodman, Noah and Jurafsky, Dan and Potts, Christopher},
  title   = {Matryoshka Attribution: Learning to Attribute Language Model Outputs to Representations and Weights},
  journal = {arXiv preprint arXiv:2609.25518},
  year    = {2026}
}

@article{gu2026trace,
  author  = {Gu, Zihan and Wang, Jiayu and Zhang, Hua and Hu, Yue},
  title   = {A Good Initialization is All You Need for Faithful Visual Attribution},
  journal = {arXiv preprint arXiv:2607.06726},
  year    = {2026}
}

@inproceedings{mueller2025mib,
  author    = {Mueller, Aaron and Geiger, Atticus and Wiegreffe, Sarah and Arad, Dana and Arcuschin, Iv{\'a}n and Belfki, Adam and Chan, Yik Siu and Fiotto-Kaufman, Jaden and Haklay, Tal and Hanna, Michael and Huang, Jing and Gupta, Rohan and Nikankin, Yaniv and Orgad, Hadas and Prakash, Nikhil and Reusch, Anja and Sankaranarayanan, Aruna and Shao, Shun and Stolfo, Alessandro and Tutek, Martin and Zur, Amir and Bau, David and Belinkov, Yonatan},
  title     = {{MIB}: A Mechanistic Interpretability Benchmark},
  booktitle = {Proceedings of the 42nd International Conference on Machine Learning (ICML)},
  year      = {2025}
}

@inproceedings{hanna2024faith,
  author    = {Hanna, Michael and Pezzelle, Sandro and Belinkov, Yonatan},
  title     = {Have Faith in Faithfulness: Going Beyond Circuit Overlap When Finding Model Mechanisms},
  booktitle = {Conference on Language Modeling (COLM)},
  year      = {2024}
}

@inproceedings{marks2025sfc,
  author    = {Marks, Samuel and Rager, Can and Michaud, Eric J. and Belinkov, Yonatan and Bau, David and Mueller, Aaron},
  title     = {Sparse Feature Circuits: Discovering and Editing Interpretable Causal Graphs in Language Models},
  booktitle = {International Conference on Learning Representations (ICLR)},
  year      = {2025}
}

@article{olah2025interference,
  author  = {Olah, Chris and Turner, Nicholas L. and Conerly, Tom},
  title   = {A Toy Model of Interference Weights},
  journal = {Transformer Circuits Thread},
  year    = {2025},
  note    = {\url{https://transformer-circuits.pub/2025/interference-weights/index.html}}
}

@inproceedings{sundararajan2017ig,
  author    = {Sundararajan, Mukund and Taly, Ankur and Yan, Qiqi},
  title     = {Axiomatic Attribution for Deep Networks},
  booktitle = {Proceedings of the 34th International Conference on Machine Learning (ICML)},
  pages     = {3319--3328},
  year      = {2017}
}

@article{erion2021eg,
  author  = {Erion, Gabriel G. and Janizek, Joseph D. and Sturmfels, Pascal and Lundberg, Scott M. and Lee, Su-In},
  title   = {Improving Performance of Deep Learning Models with Axiomatic Attribution Priors and Expected Gradients},
  journal = {Nature Machine Intelligence},
  volume  = {3},
  number  = {7},
  pages   = {620--631},
  year    = {2021}
}

@inproceedings{dhamdhere2019conductance,
  author    = {Dhamdhere, Kedar and Sundararajan, Mukund and Yan, Qiqi},
  title     = {How Important is a Neuron?},
  booktitle = {International Conference on Learning Representations (ICLR)},
  year      = {2019}
}

@inproceedings{shrikumar2017ixg,
  author    = {Shrikumar, Avanti and Greenside, Peyton and Kundaje, Anshul},
  title     = {Learning Important Features Through Propagating Activation Differences},
  booktitle = {Proceedings of the 34th International Conference on Machine Learning (ICML)},
  pages     = {3145--3153},
  year      = {2017}
}

@inproceedings{achtibat2024attnlrp,
  author    = {Achtibat, Reduan and Hatefi, Sayed Mohammad Vakilzadeh and Dreyer, Maximilian and Jain, Aakriti and Wiegand, Thomas and Lapuschkin, Sebastian and Samek, Wojciech},
  title     = {{AttnLRP}: Attention-Aware Layer-Wise Relevance Propagation for Transformers},
  booktitle = {Proceedings of the 41st International Conference on Machine Learning (ICML)},
  year      = {2024}
}

@article{jafari2025relp,
  author  = {Jafari, Farnoush Rezaei and Eberle, Oliver and Khakzar, Ashkan and Nanda, Neel},
  title   = {{RelP}: Faithful and Efficient Circuit Discovery in Language Models via Relevance Patching},
  journal = {arXiv preprint arXiv:2508.21258},
  year    = {2025}
}

@article{edin2026gim,
  author  = {Edin, Joakim and Christensen, Casper L. and Csord{\'a}s, R{\'o}bert and Ruotsalo, Tuukka and Wu, Zhengxuan and Maistro, Maria and Huang, Jing and Maal{\o}e, Lars},
  title   = {Correcting Gradient-Based Circuit Localization via Interaction-Aware Backpropagation},
  journal = {arXiv preprint arXiv:2505.17630},
  year    = {2026}
}

@inproceedings{syed2024atp,
  author    = {Syed, Aaquib and Rager, Can and Conmy, Arthur},
  title     = {Attribution Patching Outperforms Automated Circuit Discovery},
  booktitle = {Proceedings of the 7th BlackboxNLP Workshop},
  pages     = {407--416},
  year      = {2024}
}

@inproceedings{conmy2023acdc,
  author    = {Conmy, Arthur and Mavor-Parker, Augustine and Lynch, Aengus and Heimersheim, Stefan and Garriga-Alonso, Adri{\`a}},
  title     = {Towards Automated Circuit Discovery for Mechanistic Interpretability},
  booktitle = {Advances in Neural Information Processing Systems (NeurIPS)},
  volume    = {36},
  pages     = {16318--16352},
  year      = {2023}
}

@inproceedings{decao2020diffmask,
  author    = {De Cao, Nicola and Schlichtkrull, Michael S. and Aziz, Wilker and Titov, Ivan},
  title     = {How Do Decisions Emerge Across Layers in Neural Models? Interpretation with Differentiable Masking},
  booktitle = {Proceedings of the Conference on Empirical Methods in Natural Language Processing (EMNLP)},
  pages     = {3243--3255},
  year      = {2020}
}

@inproceedings{csordas2021modular,
  author    = {Csord{\'a}s, R{\'o}bert and van Steenkiste, Sjoerd and Schmidhuber, J{\"u}rgen},
  title     = {Are Neural Nets Modular? Inspecting Functional Modularity Through Differentiable Weight Masks},
  booktitle = {International Conference on Learning Representations (ICLR)},
  year      = {2021}
}

@article{davies2023dbm,
  author  = {Davies, Xander and Nadeau, Max and Prakash, Nikhil and Shaham, Tamar R. and Bau, David},
  title   = {Discovering Variable Binding Circuitry with Desiderata},
  journal = {arXiv preprint arXiv:2307.03637},
  year    = {2023}
}

@inproceedings{bhaskar2024edgepruning,
  author    = {Bhaskar, Adithya and Wettig, Alexander and Friedman, Dan and Chen, Danqi},
  title     = {Finding Transformer Circuits with Edge Pruning},
  booktitle = {Advances in Neural Information Processing Systems (NeurIPS)},
  volume    = {37},
  year      = {2024}
}

@inproceedings{louizos2018l0,
  author    = {Louizos, Christos and Welling, Max and Kingma, Diederik P.},
  title     = {Learning Sparse Neural Networks Through ${L_0}$ Regularization},
  booktitle = {International Conference on Learning Representations (ICLR)},
  year      = {2018}
}

@inproceedings{arditi2024abliteration,
  author    = {Arditi, Andy and Obeso, Oscar and Syed, Aaquib and Paleka, Daniel and Panickssery, Nina and Gurnee, Wes and Nanda, Neel},
  title     = {Refusal in Language Models is Mediated by a Single Direction},
  booktitle = {Advances in Neural Information Processing Systems (NeurIPS)},
  volume    = {37},
  year      = {2024}
}

@inproceedings{lin2024urial,
  author    = {Lin, Bill Yuchen and Ravichander, Abhilasha and Lu, Ximing and Dziri, Nouha and Sclar, Melanie and Chandu, Khyathi Raghavi and Bhagavatula, Chandra and Choi, Yejin},
  title     = {The Unlocking Spell on Base {LLMs}: Rethinking Alignment via In-Context Learning},
  booktitle = {International Conference on Learning Representations (ICLR)},
  year      = {2024}
}

@inproceedings{souly2024strongreject,
  author    = {Souly, Alexandra and Lu, Qingyuan and Bowen, Dillon and Trinh, Tu and Hsieh, Elvis and Pandey, Sana and Abbeel, Pieter and Svegliato, Justin and Emmons, Scott and Watkins, Olivia and Toyer, Sam},
  title     = {A {StrongREJECT} for Empty Jailbreaks},
  booktitle = {Advances in Neural Information Processing Systems (NeurIPS)},
  volume    = {37},
  year      = {2024}
}

@article{cobbe2021gsm8k,
  author  = {Cobbe, Karl and Kosaraju, Vineet and Bavarian, Mohammad and Chen, Mark and Jun, Heewoo and Kaiser, Lukasz and Plappert, Matthias and Tworek, Jerry and Hilton, Jacob and Nakano, Reiichiro and Hesse, Christopher and Schulman, John},
  title   = {Training Verifiers to Solve Math Word Problems},
  journal = {arXiv preprint arXiv:2110.14168},
  year    = {2021}
}

@inproceedings{hendrycks2021mmlu,
  author    = {Hendrycks, Dan and Burns, Collin and Basart, Steven and Zou, Andy and Mazeika, Mantas and Song, Dawn and Steinhardt, Jacob},
  title     = {Measuring Massive Multitask Language Understanding},
  booktitle = {International Conference on Learning Representations (ICLR)},
  year      = {2021}
}

@article{zhou2023ifeval,
  author  = {Zhou, Jeffrey and Lu, Tianyi and Mishra, Swaroop and Brahma, Siddhartha and Basu, Sujoy and Luan, Yi and Zhou, Denny and Hou, Le},
  title   = {Instruction-Following Evaluation for Large Language Models},
  journal = {arXiv preprint arXiv:2311.07911},
  year    = {2023}
}

@article{amari1998natural,
  author  = {Amari, Shun-ichi},
  title   = {Natural Gradient Works Efficiently in Learning},
  journal = {Neural Computation},
  volume  = {10},
  number  = {2},
  pages   = {251--276},
  year    = {1998}
}

@article{ollivier2017igo,
  author  = {Ollivier, Yann and Arnold, Ludovic and Auger, Anne and Hansen, Nikolaus},
  title   = {Information-Geometric Optimization Algorithms: A Unifying Picture via Invariance Principles},
  journal = {Journal of Machine Learning Research},
  volume  = {18},
  number  = {18},
  pages   = {1--65},
  year    = {2017}
}

@article{chen1997conditional,
  author  = {Chen, Sean X. and Liu, Jun S.},
  title   = {Statistical Applications of the Poisson-Binomial and Conditional Bernoulli Distributions},
  journal = {Statistica Sinica},
  volume  = {7},
  number  = {4},
  pages   = {875--892},
  year    = {1997}
}

@inproceedings{kool2019gumbel,
  author    = {Kool, Wouter and van Hoof, Herke and Welling, Max},
  title     = {Stochastic Beams and Where to Find Them: The {Gumbel}-Top-$k$ Trick for Sampling Sequences Without Replacement},
  booktitle = {Proceedings of the 36th International Conference on Machine Learning (ICML)},
  pages     = {3499--3508},
  year      = {2019}
}

@article{rubinstein1999cem,
  author  = {Rubinstein, Reuven Y.},
  title   = {The Cross-Entropy Method for Combinatorial and Continuous Optimization},
  journal = {Methodology and Computing in Applied Probability},
  volume  = {1},
  number  = {2},
  pages   = {127--190},
  year    = {1999}
}

@inproceedings{lundberg2017shap,
  author    = {Lundberg, Scott M. and Lee, Su-In},
  title     = {A Unified Approach to Interpreting Model Predictions},
  booktitle = {Advances in Neural Information Processing Systems (NeurIPS)},
  volume    = {30},
  pages     = {4765--4774},
  year      = {2017}
}

@inproceedings{wang2023ioi,
  author    = {Wang, Kevin Ro and Variengien, Alexandre and Conmy, Arthur and Shlegeris, Buck and Steinhardt, Jacob},
  title     = {Interpretability in the Wild: A Circuit for Indirect Object Identification in {GPT-2} Small},
  booktitle = {International Conference on Learning Representations (ICLR)},
  year      = {2023}
}

@article{radford2019gpt2,
  author  = {Radford, Alec and Wu, Jeffrey and Child, Rewon and Luan, David and Amodei, Dario and Sutskever, Ilya},
  title   = {Language Models are Unsupervised Multitask Learners},
  journal = {OpenAI Technical Report},
  year    = {2019}
}

@article{grattafiori2024llama3,
  author  = {Grattafiori, Aaron and Dubey, Abhimanyu and Jauhri, Abhinav and others},
  title   = {The {Llama 3} Herd of Models},
  journal = {arXiv preprint arXiv:2407.21783},
  year    = {2024}
}

@misc{meta2024llama32,
  author = {{Meta AI}},
  title  = {Llama 3.2 Model Card},
  year   = {2024},
  note   = {\url{https://huggingface.co/meta-llama/Llama-3.2-1B-Instruct}}
}

@misc{qwen2026qwen35,
  author = {{Qwen Team}},
  title  = {{Qwen3.5-9B} Model Card},
  year   = {2026},
  note   = {\url{https://huggingface.co/Qwen/Qwen3.5-9B}}
}

@article{gemma2024gemma,
  author  = {{Gemma Team}},
  title   = {{Gemma}: Open Models Based on {Gemini} Research and Technology},
  journal = {arXiv preprint arXiv:2403.08295},
  year    = {2024}
}

@inproceedings{wijk2025difftopk,
  author    = {Wijk, Klas and Vinuesa, Ricardo and Azizpour, Hossein},
  title     = {Differentiable Top-$k$: From One-Hot to $k$-Hot},
  booktitle = {Workshop on Differentiable Systems and Scientific Machine Learning @ EurIPS},
  year      = {2025}
}

@article{geiger2025causal,
  author  = {Geiger, Atticus and Ibeling, Duligur and Zur, Amir and Chaudhary, Maheep and Chauhan, Sonakshi and Huang, Jing and Arora, Aryaman and Wu, Zhengxuan and Goodman, Noah and Potts, Christopher and Icard, Thomas},
  title   = {Causal Abstraction: A Theoretical Foundation for Mechanistic Interpretability},
  journal = {Journal of Machine Learning Research},
  volume  = {26},
  number  = {83},
  pages   = {1--64},
  year    = {2025}
}

@article{shao2024deepseekmath,
  author  = {Shao, Zhihong and Wang, Peiyi and Zhu, Qihao and Xu, Runxin and Song, Junxiao and Bi, Xiao and Zhang, Haowei and Zhang, Mingchuan and Li, Y. K. and Wu, Y. and Guo, Daya},
  title   = {{DeepSeekMath}: Pushing the Limits of Mathematical Reasoning in Open Language Models},
  journal = {arXiv preprint arXiv:2402.03300},
  year    = {2024}
}

@inproceedings{dosovitskiy2021vit,
  author    = {Dosovitskiy, Alexey and Beyer, Lucas and Kolesnikov, Alexander and Weissenborn, Dirk and Zhai, Xiaohua and Unterthiner, Thomas and Dehghani, Mostafa and Minderer, Matthias and Heigold, Georg and Gelly, Sylvain and Uszkoreit, Jakob and Houlsby, Neil},
  title     = {An Image is Worth 16x16 Words: Transformers for Image Recognition at Scale},
  booktitle = {International Conference on Learning Representations (ICLR)},
  year      = {2021}
}

@inproceedings{kingma2015adam,
  author    = {Kingma, Diederik P. and Ba, Jimmy},
  title     = {Adam: A Method for Stochastic Optimization},
  booktitle = {International Conference on Learning Representations (ICLR)},
  year      = {2015}
}

@article{polyak1992acceleration,
  author  = {Polyak, Boris T. and Juditsky, Anatoli B.},
  title   = {Acceleration of Stochastic Approximation by Averaging},
  journal = {SIAM Journal on Control and Optimization},
  volume  = {30},
  number  = {4},
  pages   = {838--855},
  year    = {1992}
}

@inproceedings{deng2009imagenet,
  author    = {Deng, Jia and Dong, Wei and Socher, Richard and Li, Li-Jia and Li, Kai and Fei-Fei, Li},
  title     = {{ImageNet}: A Large-Scale Hierarchical Image Database},
  booktitle = {Proceedings of the IEEE Conference on Computer Vision and Pattern Recognition (CVPR)},
  pages     = {248--255},
  year      = {2009}
}

@article{kramar2024atpstar,
  author  = {Kram{\'a}r, J{\'a}nos and Lieberum, Tom and Shah, Rohin and Nanda, Neel},
  title   = {{AtP*}: An Efficient and Scalable Method for Localizing {LLM} Behaviour to Components},
  journal = {arXiv preprint arXiv:2403.00745},
  year    = {2024}
}

@inproceedings{yang2025gateddeltanet,
  author    = {Yang, Songlin and Kautz, Jan and Hatamizadeh, Ali},
  title     = {Gated Delta Networks: Improving {Mamba2} with Delta Rule},
  booktitle = {International Conference on Learning Representations (ICLR)},
  year      = {2025}
}

@article{ameisen2025circuit,
  author  = {Ameisen, Emmanuel and Lindsey, Jack and Pearce, Adam and Gurnee, Wes and Turner, Nicholas L. and Chen, Brian and Citro, Craig and Olah, Chris and Batson, Joshua and others},
  title   = {Circuit Tracing: Revealing Computational Graphs in Language Models},
  journal = {Transformer Circuits Thread},
  year    = {2025},
  note    = {\url{https://transformer-circuits.pub/2025/attribution-graphs/methods.html}}
}
